\documentclass[letterpaper]{article} 
\usepackage[preprint]{aaai2027}
\usepackage[hyphens]{url}  
\usepackage{graphicx} 
\usepackage{natbib}  
\usepackage{caption} 
\usepackage{algorithm}
\usepackage{algorithmic}
\usepackage{bm}
\usepackage{colortbl}
\usepackage{threeparttable}
\usepackage{booktabs}
\usepackage{amssymb}

\usepackage{newfloat}
\usepackage{listings}
\DeclareCaptionStyle{ruled}{labelfont=normalfont,labelsep=colon,strut=off} 
\floatstyle{ruled}
\newfloat{listing}{tb}{lst}{}
\floatname{listing}{Listing}

\copyrighttext{Accepted for publication at the 41st AAAI Conference on Artificial Intelligence (AAAI-27).}

\usepackage{booktabs}

\title{Face2Blood: A Physiological Foundation Model for Predicting Blood-Related Health Indicators from Face Videos}
\author{
    Yusuke Akamatsu\textsuperscript{\rm 1}\corresponding, Terumi Umematsu\textsuperscript{\rm 1}, Kentaro Nakahara\textsuperscript{\rm 1},\\Yoshinori Tamada\textsuperscript{\rm 2}, Koichi Murashita\textsuperscript{\rm 3}
}
\affiliations{
    \textsuperscript{\rm 1}Biometrics Research Laboratories, NEC Corporation, Japan\\
    \textsuperscript{\rm 2}Graduate School of Medicine, Hirosaki University, Japan\\
    \textsuperscript{\rm 3}Research Institute of Health Innovation, Hirosaki University, Japan\\

    yusuke-akamatsu@nec.com, terumi@nec.com, k-nakahara@nec.com
}

\begin{document}

\maketitle

\begin{abstract}
Blood-related health indicators play an important role in assessing the risk of serious diseases, yet their measurement typically requires invasive blood tests or specialized medical equipment.
In this work, we investigate the prediction of multiple blood-related health indicators from face videos as a step toward accessible and non-invasive health screening.
We propose Face2Blood, a physiological foundation model designed to learn transferable representations for a range of downstream health prediction tasks.
Face2Blood jointly processes remote photoplethysmography (rPPG) signals and face images through blood pressure-aware contrastive learning (BPCL) and pulse morphology learning (PML).
BPCL aligns rPPG and facial representations according to blood pressure similarity, enabling physiologically informed multimodal representation learning.
PML further encourages the rPPG encoder to capture meaningful cardiovascular characteristics by predicting pulse morphology features.
We also introduce physiological consistency, defined as the cross-modal similarity between the rPPG and face embeddings, and demonstrate its effectiveness as a confidence score for downstream predictions.
Experiments involving 6.6K individuals for foundation-model training and 1.8K individuals for downstream evaluation—the largest-scale study to date in rPPG research—demonstrate the effectiveness and generalizability of Face2Blood, which achieves a mean AUC of 0.81 across multiple blood-related risk classification tasks.
\end{abstract}

\begin{links}
    \link{Code}{https://github.com/NEC-YuAka/Face2Blood}
\end{links}

\section{Introduction}
Blood and vascular health indicators, including blood glucose, lipids, and blood pressure, are associated with serious conditions such as stroke, cardiovascular disease, and diabetes.
However, their measurement typically requires blood sampling, contact-based sensors, or specialized medical devices, limiting frequent health assessment and large-scale screening.
Camera-based physiological measurement has therefore attracted increasing attention as a low-burden and non-contact approach that can be performed using widely available imaging devices~\cite{mcduff2023camera,man2022blood}.
Such methods may enable broader health assessment and help identify individuals who should be referred for further medical testing.

Face videos provide two complementary sources of physiological information: subtle heartbeat-induced changes in skin color and visual characteristics of facial appearance.
Research on remote photoplethysmography (rPPG) has primarily focused on heart rate estimation~\cite{de2013robust,wang2016algorithmic,chen2018deepphys,liu2020multi,yu2022physformer}, with recent extensions to blood pressure estimation~\cite{luo2019smartphone,zhou2019noninvasive,rong2021blood,schrumpf2021assessment,wu2022facial}.
However, estimating a broader range of blood-related health indicators, including blood glucose and lipids, from face videos remains largely unexplored.

Foundation models learn general-purpose representations transferable across downstream tasks and have been widely studied in natural language processing and computer vision~\cite{awais2025foundation,zhou2025comprehensive}.
Despite this progress, face-video-based physiological measurement remains dominated by task-specific models, and a unified foundation model for predicting diverse blood-related health indicators has yet to be explored.

\begin{figure*}[t]
\begin{center}
\includegraphics[scale=0.33]{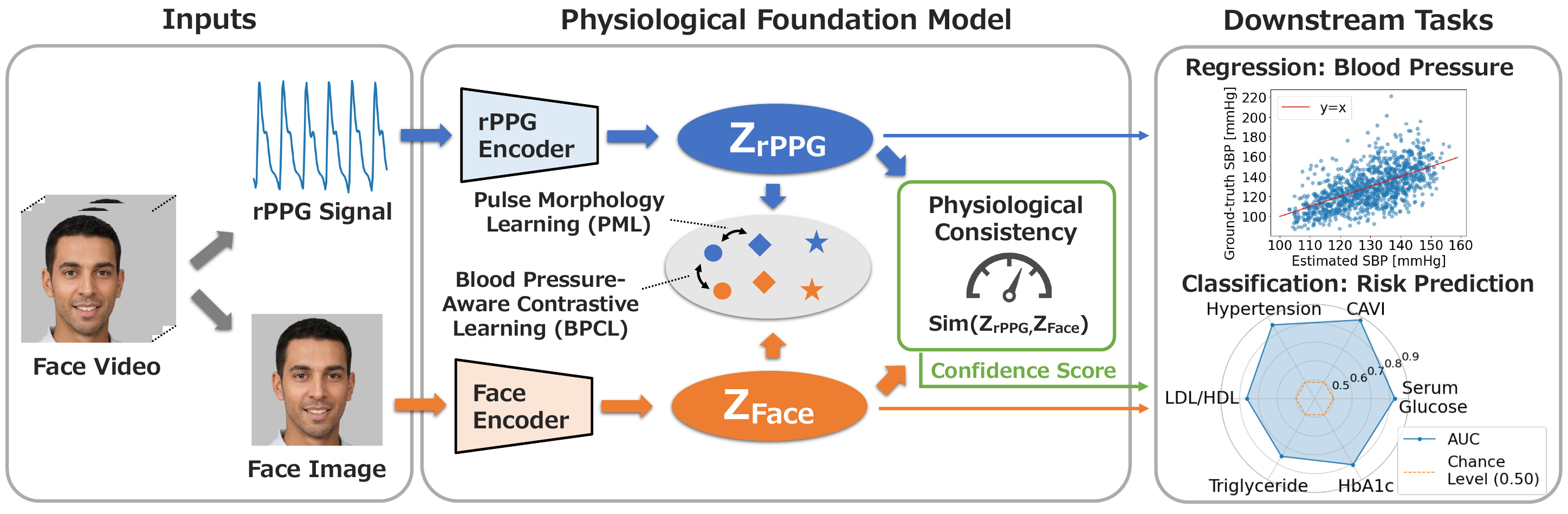}
\end{center}
\vspace{-10pt}
\caption{
Overview of Face2Blood. An rPPG signal and a face image extracted from a face video are encoded into latent representations $Z_{\rm rPPG}$ and $Z_{\rm Face}$, respectively. These representations are learned using blood pressure-aware contrastive learning (BPCL) and pulse morphology learning (PML), while their similarity is defined as physiological consistency. The learned representations and physiological consistency are transferred to downstream tasks, including blood pressure estimation as a regression task and multiple blood-related risk prediction as classification tasks. Face photo by Generated Photos (https://generated.photos/).}
\label{fig:intro}
\end{figure*}

In this paper, we propose {\bf Face2Blood} (see Figure~\ref{fig:intro}), a physiological foundation model for estimating blood-related health indicators from face videos.
Face2Blood jointly learns from two complementary modalities derived from face videos: rPPG signals and face images.
rPPG signals capture hemodynamic characteristics such as pulse waveforms, whereas face images provide complementary appearance-related cues potentially associated with physiological and metabolic status.
We introduce contrastive learning based on blood pressure similarity to learn latent representations that preserve physiological relationships across the two modalities.
Blood pressure is used because it provides a representative measure of circulatory status.
We further introduce auxiliary prediction tasks for pulse waveform characteristics, encouraging the rPPG embeddings to capture physiologically meaningful pulse morphology.
In addition, we define the similarity between the rPPG and face embeddings as {\bf physiological consistency}, which measures whether the two modalities exhibit a consistent physiological relationship.
We demonstrate that physiological consistency provides a useful measure of prediction reliability in downstream tasks.
Our main contributions are summarized as follows:
\begin{itemize}
    \item {\bf Large-scale physiological foundation model for face videos}: To the best of our knowledge, Face2Blood is the first face-video-based physiological foundation model designed for multiple blood-related health prediction tasks, trained on large-scale data including 6,626 individuals and a total of 24,684 one-minute videos.
    \item {\bf Physiological representation learning and physiological consistency}: We introduce {\bf blood pressure-aware contrastive learning (BPCL)} and {\bf pulse morphology learning (PML)} to learn transferable physiological representations. We further demonstrate that physiological consistency serves as an effective confidence score for downstream predictions.
    \item {\bf Extensive evaluation across blood-related health indicators}: We evaluate Face2Blood on seven downstream tasks, including blood pressure regression and risk classification for hypertension, arterial stiffness (cardio-ankle vascular index), blood glucose (serum glucose, HbA1c), and lipids (triglycerides, LDL/HDL ratio).
\end{itemize}

\section{Related Work}

{\bf Camera-based Physiological Measurements:}
Non-contact physiological measurement using cameras has been studied primarily in the context of heart rate estimation using rPPG.
Early rPPG methods relied mainly on handcrafted signal-processing techniques~\cite{verkruysse2008remote,poh2010non,de2013robust,wang2016algorithmic}, whereas recent approaches have employed deep neural architectures, including 2D convolutional neural networks (CNNs)~\cite{chen2018deepphys,liu2020multi,liu2023efficientphys}, 3D CNNs~\cite{yu2019remote,botina2022rtrppg}, Transformers~\cite{yu2022physformer,gupta2023radiant}, and Mamba-based models~\cite{zou2025rhythmmamba}.
Beyond heart rate estimation, rPPG has been extended to blood pressure estimation~\cite{luo2019smartphone,schrumpf2021assessment,wu2022facial,wu2023contactless,akamatsu2026u}, where pulse waveform characteristics and pulse transit time have been shown to provide useful information for blood pressure prediction.
However, the use of rPPG for estimating glucose- and lipid-related indicators remains largely unexplored, and no unified framework has been established for predicting diverse blood-related health indicators from face videos.
\\
\vspace{-10pt}
\\
{\bf Estimation of Blood-Related Health Indicators Using PPG Signals:}
Compared with rPPG, contact photoplethysmography (PPG) has been more extensively studied for estimating blood-related health indicators.
Public PPG datasets and benchmark studies have supported blood pressure estimation research~\cite{liang2018new,wang2023pulsedb,maqsood2021benchmark,gonzalez2023benchmark}, while PPG-based estimation of blood glucose~\cite{zhang2020noninvasive,gupta2021towards,jiang2025ppg} and lipid-related indicators~\cite{chen2023non,arguello2025non} has also been explored.
More recently, PPG foundation models have been developed for diverse physiological downstream tasks~\cite{abbaspourazadlarge,ding2024siamquality,pillaipapagei,saha2025pulse,chen2025gpt}.
However, PPG acquisition requires contact sensors, limiting convenience and scalability in everyday settings.
In contrast, face videos can be captured using widely available cameras and provide both rPPG signals and visual facial information as complementary sources for physiological representation learning.
\\
\vspace{-10pt}
\\
{\bf rPPG Signals and Face Images:}
Several face-video-based studies have jointly used rPPG signals and face images for stress estimation~\cite{sun2022estimating,ziaratnia2024multimodal}, emotion recognition~\cite{kumar2023interpretable}, heart disease classification~\cite{liu2022videocad}, and blood pressure estimation~\cite{akamatsu2026u}.
These methods typically combine modality-specific predictions~\cite{sun2022estimating,liu2022videocad,akamatsu2026u} or fuse their feature representations~\cite{kumar2023interpretable,ziaratnia2024multimodal}.
However, little attention has been paid to learning physiologically structured relationships between rPPG and facial representations for transfer across diverse downstream tasks.
Face2Blood addresses this gap by learning transferable multimodal representations from face videos for multiple blood-related health prediction tasks.

\section{Methodology}
\begin{figure*}[t]
\begin{center}
\includegraphics[scale=0.28]{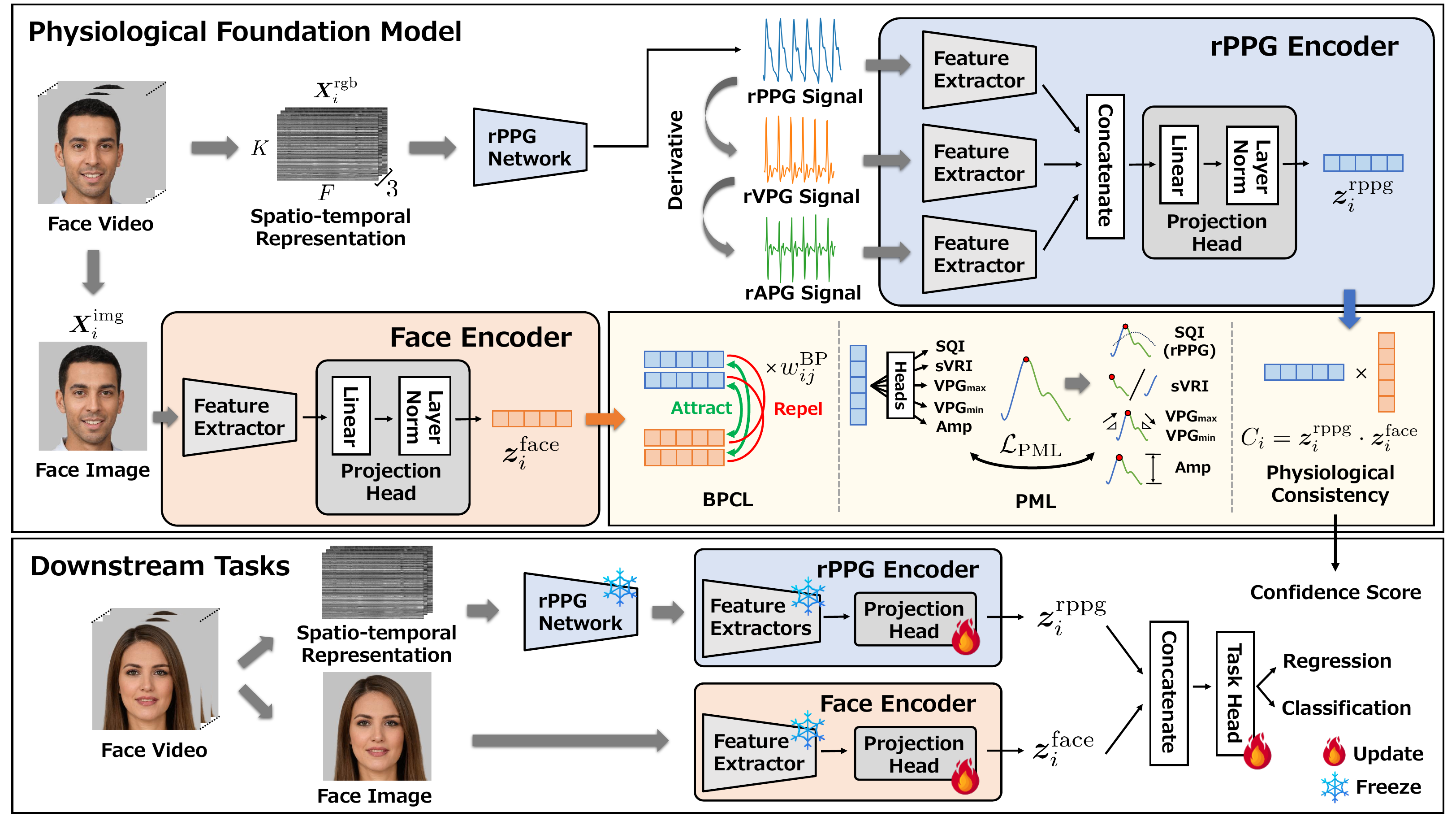}
\end{center}
\vspace{-10pt}
\caption{Pipeline of Face2Blood. The top block shows the representation learning process of the physiological foundation model, while the bottom block shows its transfer to downstream tasks.}
\label{fig:method}
\end{figure*}

Figure~\ref{fig:method} illustrates the Face2Blood pipeline.
We first describe the rPPG signals and face images used as inputs to the foundation model.
We then introduce physiological representation learning based on blood pressure-aware contrastive learning (BPCL) and pulse morphology learning (PML).
Finally, we describe physiological consistency and downstream tasks.

\subsection{Multimodal Input Processing}
Given the $i$th face video $\bm{X}_i$, we first detect facial landmarks~\cite{imaoka2021future}.
Following a camera-based heart rate estimation method~\cite{akamatsu2024calibrationphys}, we divide the region from below the eyes to the neck into a $16\times14$ grid and construct multiple regions of interest (ROIs) by combining the grid blocks.
We then generate a spatio-temporal representation
$\bm{X}_i^{\rm rgb}\in\mathbb{R}^{3\times K\times F}$
from the temporal red, green, and blue signals of the ROIs, where $K$ is the number of ROIs and $F$ is the number of frames.

To capture detailed pulse morphology, including systolic peaks and dicrotic notches, the rPPG network estimates an rPPG waveform $\hat{\bm{p}}_i\in\mathbb{R}^{F}$ from $\bm{X}_i^{\rm rgb}$ using a simultaneously recorded contact PPG waveform $\bm{p}_i\in\mathbb{R}^{F}$ as supervision.
Inspired by a camera-based blood pressure estimation method~\cite{akamatsu2026u}, we also supervise the first derivative of the PPG waveform (VPG) $\bm{p}'_i\in\mathbb{R}^{F-1}$ and its second derivative (APG) $\bm{p}''_i\in\mathbb{R}^{F-2}$.
VPG and APG capture pulse-wave characteristics associated with vascular elasticity and arterial stiffness~\cite{slapnivcar2019blood,gonzalez2023benchmark}.
Accordingly, we train the rPPG network using the following loss function:
$\mathcal{L}_{\rm rPPG}  =  \frac{\alpha}{N} \sum_{i=1}^{N} ||\bm{p}_i - \hat{\bm{p}}_i||^2 + \frac{\beta}{N} \sum_{i=1}^{N} ||\bm{p}^{\prime}_i - \hat{\bm{p}}^{\prime}_i||^2
    + \frac{\gamma}{N} \sum_{i=1}^{N} ||\bm{p}^{\prime\prime}_i - \hat{\bm{p}}^{\prime\prime}_i||^2,$
where $\alpha$ , $\beta$ , and $\gamma$ are hyperparameters that control the weights of the respective losses, and $N$ is the batch size.
Here, $\hat{\bm{p}}'_i$ and $\hat{\bm{p}}''_i$ denote the first and second derivatives of $\hat{\bm{p}}_i$.

For the visual modality, we extract a full-face image $\bm{X}_i^{\rm img}\in\mathbb{R}^{3\times H\times W}$ from the center frame of $\bm{X}_i$, where $H$ and $W$ denote its height and width.
The image is temporally aligned with the video segment used to construct $\bm{X}_i^{\rm rgb}$.

\subsection{Blood Pressure-Aware Contrastive Learning (BPCL)}
Face2Blood learns transferable physiological representations by aligning hemodynamic information from rPPG signals with complementary visual information from face images.
To organize the multimodal latent space according to physiological state, BPCL uses blood pressure as supervision.
We use blood pressure for two reasons.
First, blood pressure is a key circulatory indicator influenced by vascular elasticity, peripheral resistance, and cardiac output.
It is closely related to pulse-wave dynamics captured by rPPG signals, while face images may contain complementary visual cues associated with blood pressure and related physiological characteristics.
Second, blood pressure can be measured alongside face videos at scale.
Recent publicly available datasets containing face videos and blood pressure labels, such as VitalVideos-Worldwide~\cite{toye2025vitalvideos}, enable training with data from thousands of participants.

As a continuous clinical measure, blood pressure allows us to define graded physiological similarity between samples and thereby impose a smooth structure on the multimodal representation space.
Specifically, we use the following Gaussian kernel to measure the similarity of blood pressure: $w_{ij} = \exp\left(-\frac{(y_i-y_j)^2}{2\lambda^2}\right)$.
Here, $y_i$ and $y_j$ denote the blood pressure values of samples $i$ and $j$, respectively, and $\lambda$ is a hyperparameter.
Since blood pressure consists of systolic blood pressure (SBP) and diastolic blood pressure (DBP), we use the average of their similarity scores $w_{ij}^{\rm BP} = (w_{ij}^{\rm SBP}+w_{ij}^{\rm DBP})/2$.

The estimated rPPG waveform and its first and second derivatives, $\hat{\bm{p}}_i$, $\hat{\bm{p}}'_i$, and $\hat{\bm{p}}''_i$, are processed by three feature extractors in the rPPG encoder.
Their outputs are concatenated and projected by a linear layer followed by layer normalization to obtain the rPPG embedding $\bm{z}_i^{\rm rppg}$.
Similarly, the face image $\bm{X}_i^{\rm img}$ is processed by the face encoder and projected to the face embedding $\bm{z}_i^{\rm face}$.
Both embeddings are L2-normalized before computing their similarity.

We perform BPCL using the latent variables ${\bm z}_i^{\rm rppg}$ and ${\bm z}_i^{\rm face}$.
Unlike standard multimodal contrastive learning methods such as CLIP~\cite{radford2021learning}, which treat only matched samples as positives, BPCL assigns soft positive weights to sample pairs according to their blood pressure similarity $w_{ij}^{\rm BP}$.
Thus, rPPG and face image samples from different individuals can also form soft positive pairs when their blood pressure values are similar.
This encourages the multimodal latent space to preserve physiological similarity rather than only instance-level correspondence.
Specifically, we use the following BPCL loss to physiologically align rPPG signals with face images.
\begin{eqnarray}
\mathcal{L}_{\rm BPCL}
&=
-\frac{1}{2N}
\Bigg(
\sum_{i=1}^{N}
\sum_{j=1}^{N}
\bar{w}_{ij}^{\rm BP}
\log
\frac{\exp(s_{ij}^{\rm r\to f})}
{\sum_{k=1}^{N}\exp(s_{ik}^{\rm r\to f})}
\nonumber\\
&\quad+
\sum_{i=1}^{N}
\sum_{j=1}^{N}
\bar{w}_{ij}^{\rm BP}
\log
\frac{\exp(s_{ij}^{\rm f\to r})}
{\sum_{k=1}^{N}\exp(s_{ik}^{\rm f\to r})}
\Bigg),
\end{eqnarray}
where
\begin{eqnarray}
\bar{w}_{ij}^{\rm BP}
=
\frac{w_{ij}^{\rm BP}}
{\sum_{k=1}^{N} w_{ik}^{\rm BP}},
\end{eqnarray}
\begin{eqnarray}
s_{ij}^{\rm r\to f}
=
\frac{
\bm{z}_{i}^{\rm rppg}\cdot \bm{z}_{j}^{\rm face}
}{
\tau
},
\quad
s_{ij}^{\rm f\to r}
=
\frac{
\bm{z}_{i}^{\rm face}\cdot \bm{z}_{j}^{\rm rppg}
}{
\tau
}.
\end{eqnarray}
Here, $\bar{w}_{ij}^{\rm BP}$ is the blood pressure similarity normalized over all candidate samples in the batch.
In Eq.~(3), $s_{ij}^{\rm r\to f}$ represents the similarity from rPPG to face image embeddings, while $s_{ij}^{\rm f\to r}$ represents the similarity from face image to rPPG embeddings, and $\tau$ is a temperature parameter.
Through this bidirectional objective, BPCL structures the shared latent space according to continuous blood pressure similarity.

\subsection{Pulse Morphology Learning (PML)}
Blood-related health indicators, such as blood pressure and blood glucose, are associated with changes in pulse morphology~\cite{frey2022blood,zhang2020noninvasive}.
We therefore introduce PML, which predicts multiple pulse morphology and signal-quality descriptors from the rPPG embedding to encourage physiologically meaningful representation learning.
Inspired by PaPaGei~\cite{pillaipapagei}, we first adopt the following signal quality index (SQI) and stress-induced vascular response index (sVRI).
\begin{eqnarray}
SQI(\hat{\bm{p}}) = \frac{m_3}{m_2^{3/2}}, \quad sVRI(\bm{x})= \frac{\mathrm{sys}\sum_{t=\mathrm{sys}+1}^{n}x[t]}{(n-\mathrm{sys})\sum_{t=1}^{\mathrm{sys}}x[t]},
\end{eqnarray}
where $\hat{\bm{p}}$ is the rPPG waveform,  $\bm{x}=\{x[t]\}_{t=1}^{n}$ is a single-beat PPG waveform,  $\mathrm{sys}+1$ denotes the systolic peak index, and $n$ denotes the waveform length.
For $SQI$, $m_i=\frac{1}{F}\sum_{t=1}^{F}(\hat{p}[t]-\mathrm{mean}(\hat{\bm{p}}))^i$ denotes the $i$th central moment of the rPPG waveform, and $SQI$ corresponds to its skewness.
$sVRI$ is the ratio between the mean PPG signals in the pre- and post-systolic phases.
We further introduce the maximum and minimum values of the VPG signal ($VPG_{max}$ and $VPG_{min}$) and the pulse amplitude ($Amp$).
$VPG_{max}$ and $VPG_{min}$ correspond to the rising and falling slopes of the PPG waveform, respectively.
$SQI$ is calculated from the estimated rPPG waveform $\hat{\bm{p}}$, whereas $sVRI$, $VPG_{\max}$, $VPG_{\min}$, and $Amp$ are calculated from the reference PPG waveform $\bm{p}$.
This is because $SQI$ is intended to capture the quality of the estimated rPPG signal, while the remaining descriptors provide supervision for accurate pulse morphology.
The five descriptors are predicted from $\bm{z}_i^{\rm rppg}$ using separate linear heads.
The PML loss is defined as the mean squared error (MSE) loss: 
\begin{eqnarray}
\mathcal{L}_{\rm PML} = \sum_{m \in M} w_m \cdot {\rm MSE}(\hat{y}_m,{y}_m),
\end{eqnarray}
where $M=\{SQI,sVRI,VPG_{max},VPG_{min},Amp\}$, $w_m$ is a weighting hyperparameter used to balance the loss scales across descriptors, $\hat{y}_m$ and ${y}_m$ denote the predicted and target values, respectively.

Ultimately, Face2Blood is trained using the following loss function:
$\mathcal{L} = 
\mathcal{L}_{\rm rPPG} + \mathcal{L}_{\rm BPCL} + \mathcal{L}_{\rm PML}$.

\subsection{Physiological Consistency and Downstream Tasks}
Through BPCL, Face2Blood learns to align rPPG signals and face images according to their blood pressure similarity.
Therefore, when the rPPG and face embeddings from the same individual are close, the two modalities can be interpreted as providing consistent information about the underlying physiological state.
Conversely, a large distance between the embeddings may indicate a mismatch between the physiological information captured by the two modalities.
Based on this intuition, we define the cosine similarity between the rPPG and face embeddings of the same individual as physiological consistency.
Physiological consistency is computed using the embeddings obtained from the pretrained foundation model before task-specific adaptation, making it a task-independent measure derived directly from the pretrained multimodal representation space.
For sample $i$, physiological consistency $C_i$ is calculated as
\begin{eqnarray}
C_i = \bm{z}_{i}^{\rm rppg}\cdot \bm{z}_{i}^{\rm face}.
\end{eqnarray}
We evaluate $C_i$ as a confidence score for downstream predictions, based on the hypothesis that predictions are more reliable when the two modalities provide mutually consistent physiological information.

We next transfer the representations learned by the foundation model to downstream tasks.
Because preparing a separate rPPG network, rPPG encoder, and face encoder for every downstream task would substantially increase the model size, Face2Blood shares the parameter-intensive components across tasks.
As shown in Fig.~\ref{fig:method}, we freeze the rPPG network and the feature extractors of the rPPG and face encoders, while updating only the projection heads and a lightweight task head for each downstream task.
This design enables efficient adaptation to multiple tasks with only a small number of task-specific parameters.

For each downstream task, the rPPG and face embeddings, $\bm{z}_{i}^{\rm rppg}$ and $\bm{z}_{i}^{\rm face}$, are concatenated and fed into a linear task head.
For blood pressure regression, the task head outputs two continuous values corresponding to SBP and DBP.
For each binary classification task, it outputs two class logits.
The projection heads and task head are trained using MSE loss for regression and cross-entropy loss for classification.

\section{Experiments}

\subsection{Setup for Foundation Model}

{\bf Datasets:} We use the VitalVideos-Worldwide~\cite{toye2025vitalvideos} and FaceBP~\cite{akamatsu2026u} datasets to train the foundation model.
Both datasets contain 60-second face videos with corresponding blood pressure measurements and contact PPG signals.
VitalVideos-Worldwide includes 6,169 subjects recorded using a Basler acA1440-220 and an iPhone 15 Pro.
We reserve 600 subjects for downstream evaluation and use the remaining 5,569 subjects for foundation-model training.
FaceBP includes 1,057 subjects recorded using a Logitech C920n webcam, Google Pixel 7, and iPhone 14.
In total, the foundation model is trained on {\bf 6,626 individuals} and {\bf 24,684 one-minute videos} recorded using {\bf five cameras}, covering {\bf a broad range of skin tones} across Fitzpatrick skin types 1--6.
\\
\vspace{-10pt}
\\
{\bf Implementation:}
The number of rPPG ROIs is set to $K=224$, the face image size to $H=W=224$, and the number of frames to $F=150$, corresponding to 5 seconds at 30 FPS; the 60-FPS VitalVideos-Worldwide videos are downsampled accordingly.
We employ PhysNet2D~\cite{akamatsu2024calibrationphys} as the rPPG network and ResNet1D~\cite{schrumpf2021assessment} as the feature extractor in the rPPG encoder.
We also adopt ViT-B/16~\cite{dosovitskiy2020image}, initialized with FaRL~\cite{zheng2022general} weights pre-trained for general face tasks, as the feature extractor in the face encoder.
We split the data samples into 90\% for training and 10\% for validation.
The hyperparameters $\lambda$ and $\tau$ are empirically set to 7 and 0.07, respectively.
Based on the validation loss, the weighting hyperparameters are set to $\alpha=5$, $\beta=10$, $\gamma=15$, $w_{SQI}=w_{VPG_{max}}=w_{VPG_{min}}=50$, and $w_{sVRI}=w_{Amp}=5$.
To cover high and low blood pressure ranges, samples with SBP below 110 or above 150 mmHg, or DBP below 70 or above 100 mmHg, are oversampled by a factor of two.
For each epoch, we randomly sample ten 5-second clips from each 60-second video.
The model is trained for 30 epochs using Adam~\cite{kingma2014adam} with a batch size of 64 per GPU and learning rates of $10^{-6}$ for the pre-trained ViT-B/16 and $10^{-3}$ for all other modules.
We use the checkpoint with the lowest validation loss for downstream evaluation.
All models are implemented in PyTorch~\cite{paszke2019pytorch} and trained on eight NVIDIA A100 GPUs.

\setlength{\tabcolsep}{4pt}
\begin{table*}[t]
\caption{Intra-dataset results for SBP and DBP regression. Lower MAE ($\downarrow$) and higher correlation ($\uparrow$) indicate better performance. The best and second-best results are shown in \textbf{bold} and \underline{underline}, respectively.}
\vspace{-10pt}
\label{table:intra}
\begin{center}
\scalebox{0.72}{
\begin{tabular}{lccccccccccccccccc}  \noalign{\hrule height 1.3pt} \noalign{\smallskip}
        & \multicolumn{5}{c}{VitalVideos-Fair~\cite{toye2025vitalvideos}} & &  \multicolumn{5}{c}{Iwaki24} & &  \multicolumn{5}{c}{MSPM~\cite{speth2024mspm}}
        \\ \noalign{\smallskip}
        \cline{2-6} \cline{8-12} \cline{14-18} \noalign{\smallskip}
        & \multicolumn{2}{c}{SBP} & &  \multicolumn{2}{c}{DBP} & & \multicolumn{2}{c}{SBP} & & \multicolumn{2}{c}{DBP} & & \multicolumn{2}{c}{SBP} & & \multicolumn{2}{c}{DBP}
        \\ \noalign{\smallskip}
        \cline{2-3} \cline{5-6} \cline{8-9} \cline{11-12} \cline{14-15} \cline{17-18}
        \noalign{\smallskip}
        Blood pressure estimation methods &  MAE$\downarrow$ & Corr.$\uparrow$ & & MAE$\downarrow$ & Corr.$\uparrow$ & & MAE$\downarrow$ & Corr.$\uparrow$ & & MAE$\downarrow$ & Corr.$\uparrow$ & & MAE$\downarrow$ & Corr.$\uparrow$ & & MAE$\downarrow$ & Corr.$\uparrow$    \\ \noalign{\smallskip} \hline
        \noalign{\smallskip}
        Mean Regressor & 15.18 & - & & 8.93 & - & & 15.92 & - & & 9.55 & - & & 9.08 & - & & 7.15 & -       \\
        Zhou et al.~\cite{zhou2019noninvasive} & 15.04 & 0.104 & & 8.80 & 0.116 & & 15.84 & 0.114 & & 9.50 & 0.109 & & 8.76 & 0.192 & & 6.94 & 0.092    \\
        ResNet1D~\cite{schrumpf2021assessment} & 14.79 & 0.178 & & 8.82 & 0.143 & & 13.91 & 0.481 & & 9.08 & 0.271 & & 9.90 & -0.036 & & 7.07 & 0.246    \\
        AlexNet1D~\cite{schrumpf2021assessment} & 15.34 & -0.104 & & 8.87 & 0.087 & & 15.18 & 0.305 & & 9.42 & 0.148 & & 10.04 & -0.050 & & 7.01 & 0.123     \\
        S-Net~\cite{wu2022facial} & 14.19 & 0.341 & & 8.73 & 0.218 & & 13.75 & 0.499 & & 9.12 & 0.280 & & 9.08 & -0.012 & & 6.75 & 0.255   \\
        FS-Net~\cite{wu2022facial} & 14.40 & 0.304 & & \underline{8.62} & 0.260 & & 13.73 & 0.502 & & 9.07 & 0.301 & & 9.59 & 0.076 & & \underline{6.74} & 0.255      \\
        CWT-CNN~\cite{trirongjitmoah2024assessing} & 15.46 & 0.010 & & 8.80 & 0.137 & & 15.20 & 0.290 & & 9.31 & 0.198 & & 9.48 & -0.103 & & 6.82 & 0.200     \\
        U-FaceBP~\cite{akamatsu2026u} & \underline{13.79} & \underline{0.361} & & 8.65 & \underline{0.268} & & \underline{12.65} & {\bf 0.625} & & \underline{8.68} & {\bf 0.425} & & \underline{8.09} & \underline{0.483} & & 6.79 & \underline{0.307} \\
        {\bf Face2Blood (Ours)} & {\bf 13.58} & {\bf 0.376} & & {\bf 8.34} & {\bf 0.344} & & {\bf 12.12} & \underline{0.610} & & {\bf 8.56} & \underline{0.415} & & {\bf 7.97} & {\bf 0.577} & & {\bf 6.29} & {\bf 0.456} 
        \\ \noalign{\smallskip} \noalign{\hrule height 1.3pt}
        \end{tabular}
}
\vspace{-10pt}
\end{center}
\end{table*}
\setlength{\tabcolsep}{1.4pt}

\setlength{\tabcolsep}{4pt}
\begin{table}[t]
\caption{Cross-dataset results for SBP and DBP regression. Models trained on VitalVideos-Fair are directly evaluated on Iwaki24 and MSPM without target-dataset adaptation.}
\vspace{-10pt}
\label{table:cross}
\begin{center}
\scalebox{0.67}{
\begin{tabular}{lccccccccccc}  \noalign{\hrule height 1.3pt} \noalign{\smallskip}
         & \multicolumn{5}{c}{VitalVideos-Fair $\to$ Iwaki24} & & \multicolumn{5}{c}{VitalVideos-Fair $\to$ MSPM}
         \\ \noalign{\smallskip}
         \cline{2-6} \cline{8-12} 
         \noalign{\smallskip}
         & \multicolumn{2}{c}{SBP} & & \multicolumn{2}{c}{DBP} & & \multicolumn{2}{c}{SBP} & & \multicolumn{2}{c}{DBP}
        \\ \noalign{\smallskip}
        \cline{2-3} \cline{5-6} \cline{8-9} \cline{11-12}
        \noalign{\smallskip}
         &  MAE$\downarrow$ & Corr.$\uparrow$ & & MAE$\downarrow$ & Corr.$\uparrow$ & & MAE$\downarrow$ & Corr.$\uparrow$  & & MAE$\downarrow$ & Corr.$\uparrow$  \\ \noalign{\smallskip} \hline
        \noalign{\smallskip} 
        U-FaceBP &  13.82 & {\bf 0.592} & & 9.06 & 0.306 & & 12.29 & 0.267 & & 8.32 & 0.265  \\
        {\bf Face2Blood} &  {\bf 12.99} & 0.549 & & {\bf 8.83} & {\bf 0.404} & & {\bf 8.00} & {\bf 0.439} & & {\bf 6.14} & {\bf 0.487} 
        \\ \noalign{\smallskip} \noalign{\hrule height 1.3pt}
        \end{tabular}
}
\vspace{-10pt}
\end{center}
\end{table}
\setlength{\tabcolsep}{1.4pt}

\vspace{-5pt}
\subsection{Setup for Downstream Tasks}

{\bf Datasets:} 
We use the VitalVideos-Fair~\cite{toye2025vitalvideos}, Iwaki24~\footnote{It consists of data from the IWAKI Study collected during the 2024 annual community health checkup conducted in Hirosaki City, Japan, under the Iwaki Health Promotion Project (https://coi.hirosaki-u.ac.jp/en/).}, and MSPM~\cite{speth2024mspm} datasets for downstream evaluation.
VitalVideos-Fair comprises 600 subjects held out from VitalVideos-Worldwide, with 100 subjects from each of the six Fitzpatrick skin types to ensure balanced skin-tone representation.
Iwaki24 was collected for this study and comprises 1,105 East Asian subjects aged 20--88 years, including 420 males and 685 females.
It contains face videos with corresponding blood pressure, arterial stiffness, and blood test measurements.
The 30-second videos were recorded using the same three cameras as FaceBP.
The Iwaki24 data collection was approved by the institutional ethics review board.
MSPM comprises 103 subjects with face videos and corresponding blood pressure measurements.
It contains approximately 50-second frontal videos captured using a DFK 33UX290 RGB camera during two resting blood pressure measurement sessions.
In total, the three downstream datasets comprise {\bf 1,808 individuals}, with no subject overlap with the foundation-model training data.
\\
\vspace{-10pt}
\\
{\bf Implementation:}
For regression tasks, we use a task head that jointly predicts SBP and DBP.
For classification tasks, we define two classes—“at risk” and “not at risk” (healthy)—for each blood indicator (see Supplement~A).
We construct balanced datasets with equal numbers of samples from the two classes.
For each task, we perform five-fold subject-wise cross-validation, using 80\% of the subjects for training and 20\% for testing in each fold.
This setup ensures that the subjects do not overlap between the training and test data. 
We use 10\% of the training data for validation.
Only the projection and task heads are trained for 10 epochs, and the checkpoint with the lowest validation loss is used for testing.
The batch size is 32, and the learning rates are set to $10^{-5}$ for VitalVideos-Fair and Iwaki24 and $10^{-4}$ for MSPM.

\vspace{-5pt}
\subsection{Results for Blood Pressure Regression}

{\bf Intra-dataset Evaluation:}
Table~\ref{table:intra} presents the intra-dataset results for SBP and DBP regression on VitalVideos-Fair (Basler camera), Iwaki24 (webcam), and MSPM, evaluated using mean absolute error (MAE) and Pearson's correlation coefficient (Corr.).
We compare Face2Blood with eight blood pressure estimation methods.
Except for the Mean Regressor and Zhou et al., all comparison models are pre-trained on the same data as Face2Blood, followed by downstream training of their projection and task heads.
The Mean Regressor is a baseline that outputs the mean value of the training data.
Zhou et al. use a conventional regression function based on rPPG-derived features and body mass index (BMI) estimated from face images, but achieve only marginal improvements over the Mean Regressor.
ResNet1D, AlexNet1D, S-Net, and CWT-CNN are neural networks that use rPPG signals extracted by signal-processing methods such as POS~\cite{wang2016algorithmic}; however, their performance is limited by reliance on handcrafted rPPG extraction.
FS-Net additionally incorporates heart rate variability (HRV), face-estimated BMI, and other factors, yielding modest improvements.
U-FaceBP is a state-of-the-art method that integrates predictions from rPPG signals and face images through uncertainty-aware fusion, and achieves the strongest overall performance among the comparison methods.
Face2Blood achieves the best results on 10 of the 12 metrics, outperforming U-FaceBP on most metrics.
The scatter plot of Face2Blood's SBP predictions on Iwaki24 is shown in Fig.~\ref{fig:intro}.
These results demonstrate the effectiveness of jointly learning representations from rPPG signals and face images for blood pressure estimation.
\\
\vspace{-10pt}
\\
{\bf Cross-dataset Evaluation:}
Table~\ref{table:cross} presents the cross-dataset results for Face2Blood and the strongest baseline, U-FaceBP.
Both models are trained on VitalVideos-Fair and directly evaluated on Iwaki24 and MSPM.
Face2Blood outperforms U-FaceBP on seven of the eight metrics, with particularly substantial improvements on MSPM.
Moreover, its cross-dataset performance remains reasonably close to its intra-dataset performance on both target datasets, suggesting robust cross-dataset generalization.

\setlength{\tabcolsep}{4pt}
\begin{table}[t]
\caption{ROC-AUC for blood-related risk classification.}
\vspace{-10pt}
\label{table:risk}
\begin{center}
\scalebox{0.69}{
\begin{tabular}{lccccccc}  \noalign{\hrule height 1.3pt} \noalign{\smallskip}
        & \multicolumn{7}{c}{Iwaki24}
        \\ \noalign{\smallskip}
        \cline{2-8}  \noalign{\smallskip}
        Foundation models & HT & CAVI & SG & HbA1c & TG & LH & Mean  \\ 
        \noalign{\smallskip} \hline \noalign{\smallskip}
        \textit{Physiological}: & & &   \\
        PaPaGei~\cite{pillaipapagei} & 0.672 & 0.629 & 0.492 & 0.582 & 0.477 & 0.514 & 0.561     \\
        Pulse-PPG~\cite{saha2025pulse} & 0.682  & 0.725 & 0.438 & 0.515 & 0.508 & 0.516 & 0.564 \\
        \noalign{\smallskip} \hline \noalign{\smallskip}
        \textit{Facial}: & & &   \\
        FRL~\cite{bulat2022pre} & 0.773 & 0.839 & 0.713 & 0.774 & 0.663 & 0.618 & 0.730 \\
        FaRL~\cite{zheng2022general} & 0.790 & 0.854 & \underline{0.791} & 0.785 & \underline{0.718} & 0.653 & 0.765   \\
        PCL~\cite{liu2023pose} & 0.666 & 0.741 & 0.725 & 0.690 & 0.596 & 0.550 & 0.661 \\
        \noalign{\smallskip} \hline \noalign{\smallskip}
        \textit{Physiological \& Facial}: & & &   \\
        PaPaGei+FaRL & \underline{0.798} & 0.866 & 0.761 & \underline{0.794} & 0.713 & \underline{0.707} & \underline{0.773} \\
        Pulse-PPG+FaRL & 0.793 & \underline{0.880} & 0.713 & 0.778 & 0.714 & 0.604 & 0.747 \\
        {\bf Face2Blood (Ours)} & {\bf 0.852} & {\bf 0.882} & {\bf 0.826} & {\bf 0.807} & {\bf 0.755} & {\bf 0.762} & {\bf 0.814}
        \\ \noalign{\smallskip} \noalign{\hrule height 1.3pt} \noalign{\smallskip}
        \multicolumn{8}{c}{HT = Hypertension, CAVI = Cardio-Ankle Vascular Index, SG = Serum Glucose,} \\
        \multicolumn{8}{c}{HbA1c = Hemoglobin A1c, TG = Triglycerides, LH = LDL/HDL Ratio}
        \end{tabular}
}
\vspace{-10pt}
\end{center}
\end{table}
\setlength{\tabcolsep}{1.4pt}

\setlength{\tabcolsep}{4pt}
\begin{table}[t]
\caption{Ablation study for representation learning.}
\vspace{-13pt}
\label{table:ablation}
\begin{center}
\scalebox{0.72}{
\begin{tabular}{lccccccccccc}  \noalign{\hrule height 1.3pt} \noalign{\smallskip}
        & & & & \multicolumn{7}{c}{Iwaki24}
        \\ \noalign{\smallskip}
        \cline{5-11}  \noalign{\smallskip}
        & CLIP & BPCL & PML & HT & CAVI & SG & HbA1c & TG & LH & Mean  \\ \noalign{\smallskip} \hline
        \noalign{\smallskip} 
        (a) & $\checkmark$ & & & 0.815 & 0.850 & 0.798 & 0.765 & \underline{0.736} & \underline{0.704} & 0.778   \\
        (b) & $\checkmark$ & & $\checkmark$ & 0.811 & 0.861 & 0.705 & 0.684 & 0.693 & 0.635 & 0.732   \\ 
        (c) & & $\checkmark$ & & {\bf 0.861} & \underline{0.873} & \underline{0.823} & \underline{0.800} & 0.717 & 0.665 & \underline{0.790}  \\
        (d) & & & $\checkmark$ & 0.809 & \underline{0.873} & 0.739 & 0.787 & 0.727 & 0.677 & 0.769  \\
        \rowcolor[rgb]{0.9, 0.9, 0.9}
        (e) & & $\checkmark$ & $\checkmark$ & \underline{0.852} & {\bf 0.882} & {\bf 0.826} & {\bf 0.807} & {\bf 0.755} & {\bf 0.762} & {\bf 0.814}
        \\ \noalign{\smallskip} \noalign{\hrule height 1.3pt} \noalign{\smallskip}
        \end{tabular}
}
\vspace{-20pt}
\end{center}
\end{table}
\setlength{\tabcolsep}{1.4pt}

\vspace{-5pt}
\subsection{Results for Blood-Related Risk Classification}

{\bf Comparison with Foundation Models:}
Table~\ref{table:risk} reports the ROC-AUC for six blood-related risk classification tasks and their mean performance on the Iwaki24 dataset (webcam).
We compare Face2Blood with existing foundation models (FMs), including physiological FMs for PPG signals and facial FMs for facial representation learning.
The physiological and facial FMs use the same rPPG signals and face images as Face2Blood, respectively, with additional projection and task heads trained for downstream tasks.
The physiological FMs show limited performance, suggesting a domain gap between contact PPG and rPPG signals.
The facial FMs perform relatively well, with FaRL achieving a mean AUC of 0.765.
Combining physiological and facial FMs further improves performance, as demonstrated by PaPaGei+FaRL.
Face2Blood outperforms all compared FMs, achieving the highest mean AUC of 0.814 (see Fig.~\ref{fig:intro} for performance across the six tasks).
To assess performance beyond demographics, we compare Face2Blood with an age-and-gender baseline; Face2Blood achieves a higher mean AUC (0.814 vs. 0.746; see Supplement B).
Face2Blood achieves the highest performance for vascular-related risks (HT, CAVI), followed by glucose-related risks (SG, HbA1c) and lipid-related risks (TG, LH).
These results demonstrate the effectiveness of a multimodal FM specifically designed for joint representation learning from rPPG signals and face images.
\\
\vspace{-10pt}
\\
{\bf Ablation Study:} 
We conduct an ablation study to evaluate the effectiveness of the representation-learning components in Face2Blood.
Table~\ref{table:ablation} compares CLIP~\cite{radford2021learning}, BPCL, PML, and their combinations.
BPCL outperforms CLIP in mean AUC, demonstrating the benefit of incorporating blood pressure similarity into multimodal contrastive learning.
BPCL alone achieves the best performance for HT, but shows relatively limited performance on lipid-related risks.
PML alone and CLIP+PML show insufficient performance on several tasks.
Combining BPCL and PML achieves the highest mean AUC and the best results on most tasks, demonstrating their complementary effectiveness across diverse blood-related risks.
Furthermore, the rPPG-only and face image-only variants achieve mean AUCs of 0.702 and 0.790, respectively, while combining both modalities improves the mean AUC to 0.814, confirming the effectiveness of using both modalities (see Supplement B for details).

\begin{figure}[t]
\begin{center}
\includegraphics[scale=0.27]{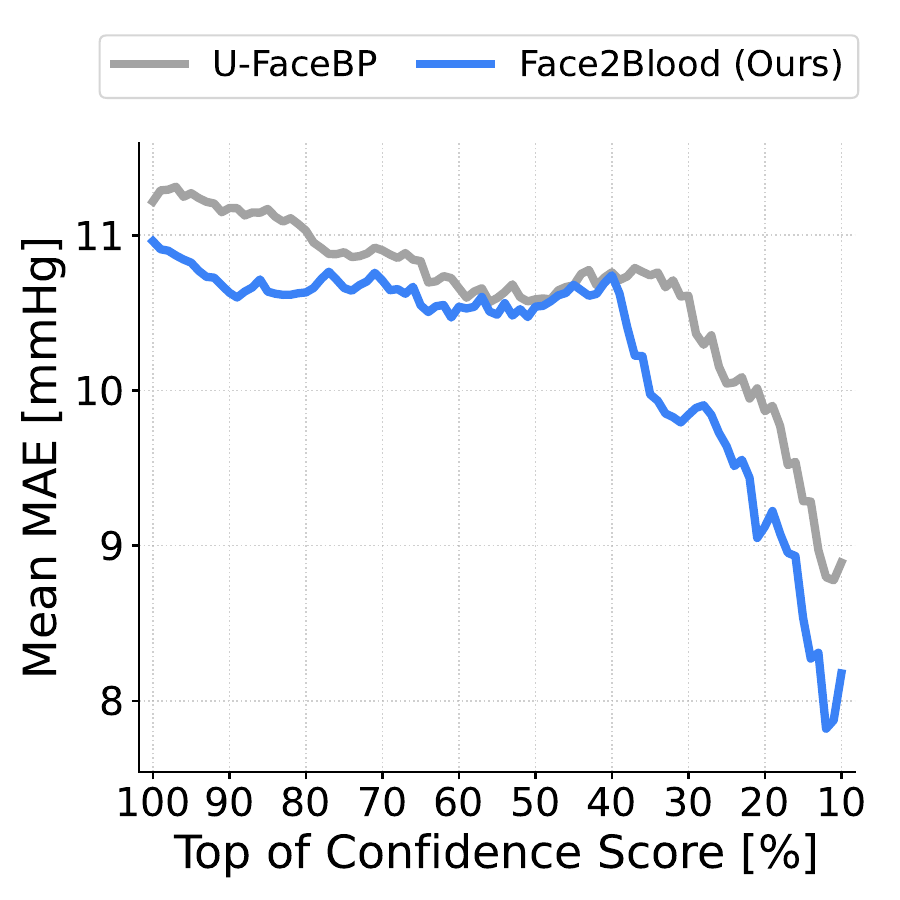}
\includegraphics[scale=0.27]{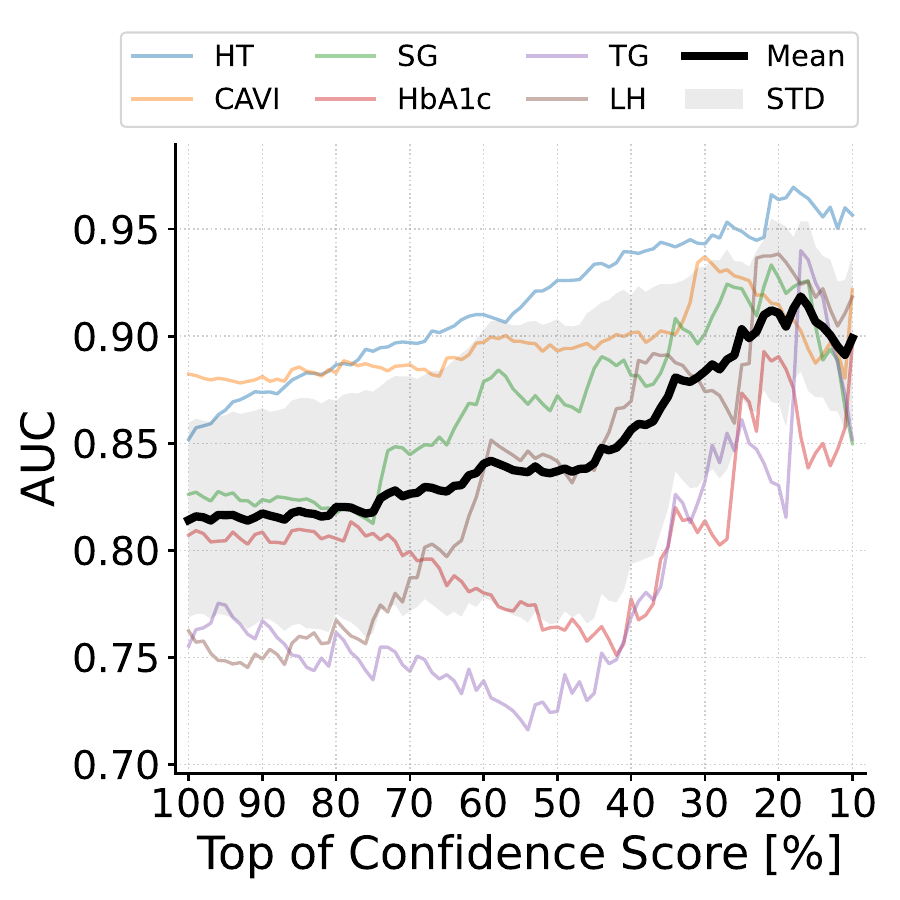}
\end{center}
\vspace{-10pt}
\caption{Relationship between confidence scores and prediction performance for regression on VitalVideos-Fair (left) and classification on Iwaki24 (right). The horizontal axis denotes the percentage of samples retained after ranking them by confidence, from all samples (100\%) to the top 10\% most confident samples.}
\label{fig:Conf}
\vspace{-8pt}
\end{figure}

\begin{figure}[t]
\begin{center}
\includegraphics[scale=0.24]{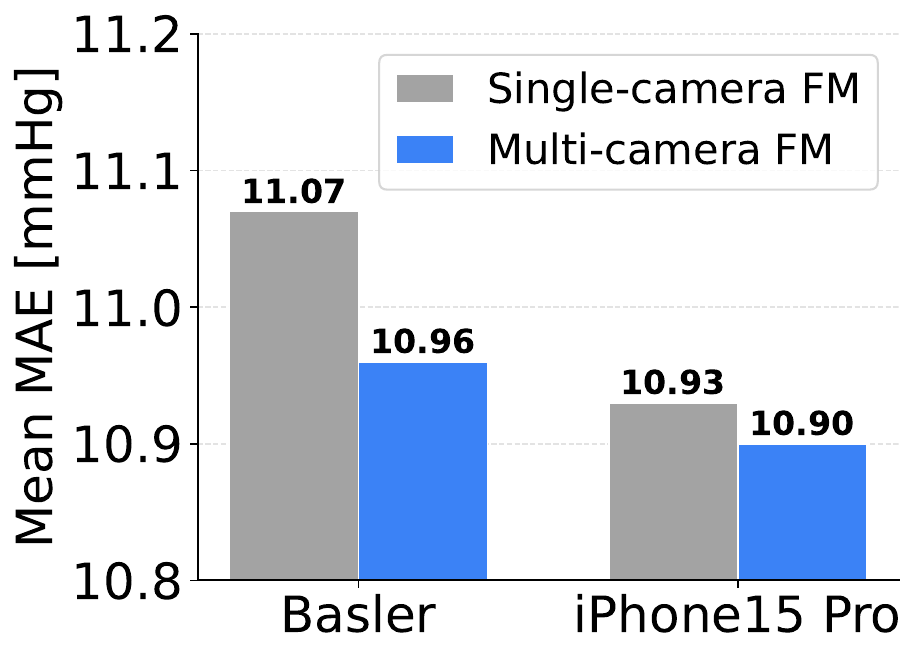}
\includegraphics[scale=0.24]{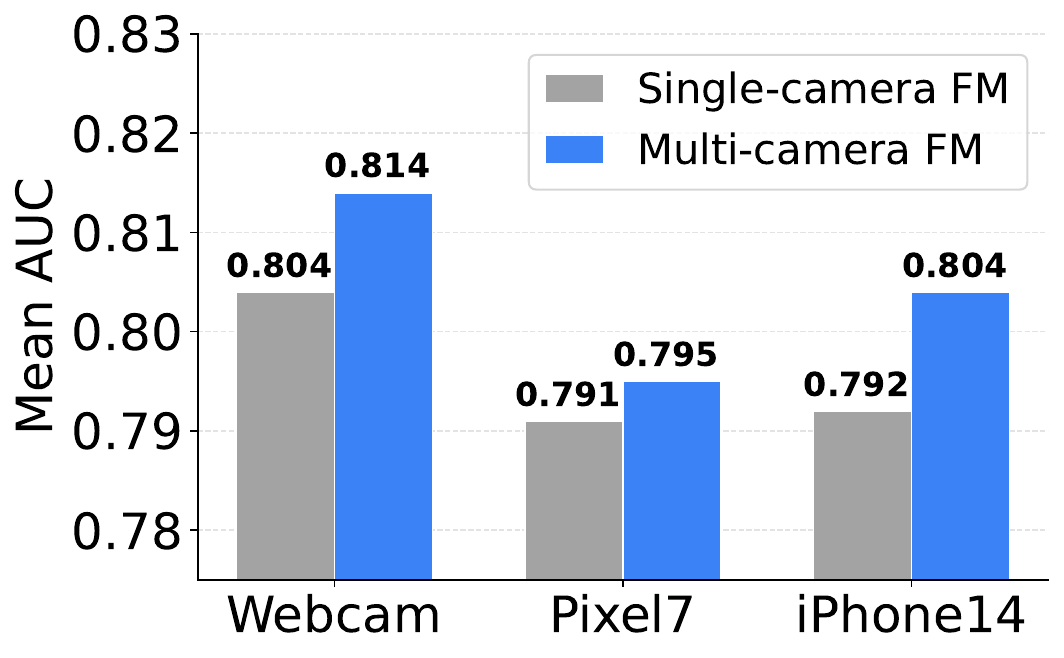}
\end{center}
\vspace{-10pt}
\caption{Downstream performance across cameras for regression on VitalVideos-Fair (left) and classification on Iwaki24 (right). FMs trained using a single camera and all five cameras are compared.}
\label{fig:Camera}
\vspace{-10pt}
\end{figure}

\begin{figure}[t]
\begin{center}
\includegraphics[scale=0.26]{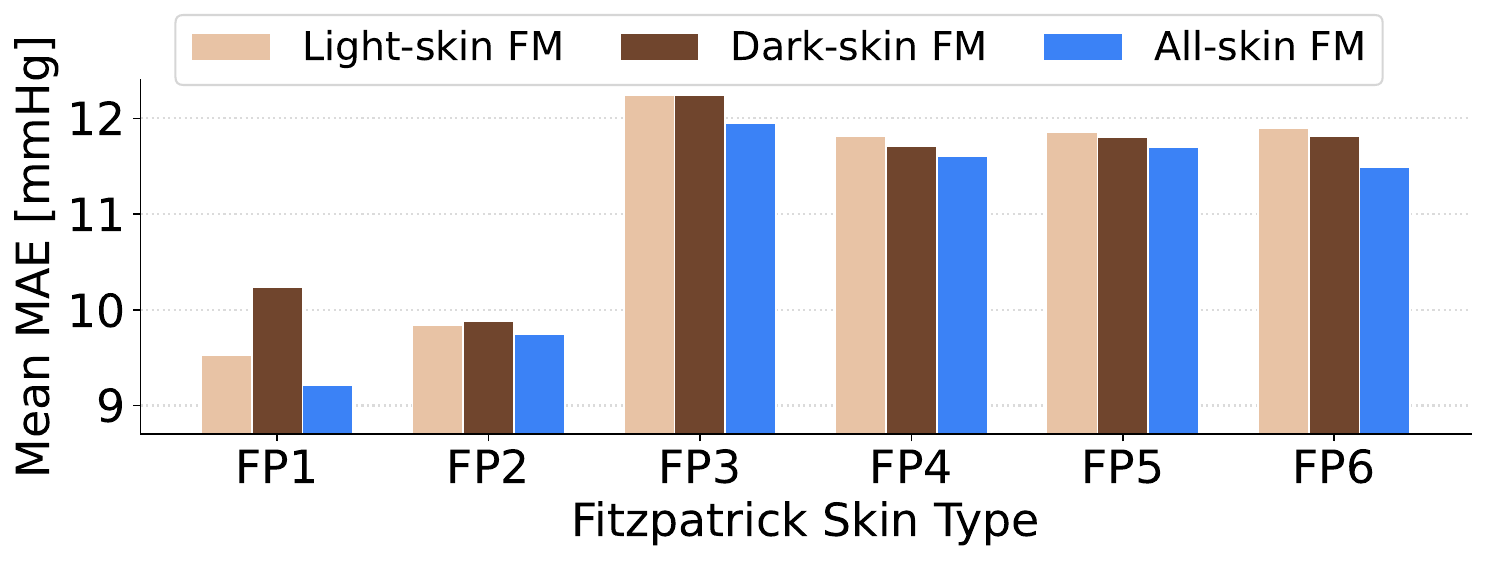}
\end{center}
\vspace{-12pt}
\caption{Downstream regression performance across Fitzpatrick (FP) skin types on VitalVideos-Fair. FMs trained on light skin tones (FP 1--3), dark skin tones (FP 4--6), and all skin tones are compared.}
\label{fig:Skin}
\vspace{-5pt}
\end{figure}

\begin{figure}[thb]
\begin{center}
\includegraphics[scale=0.205]{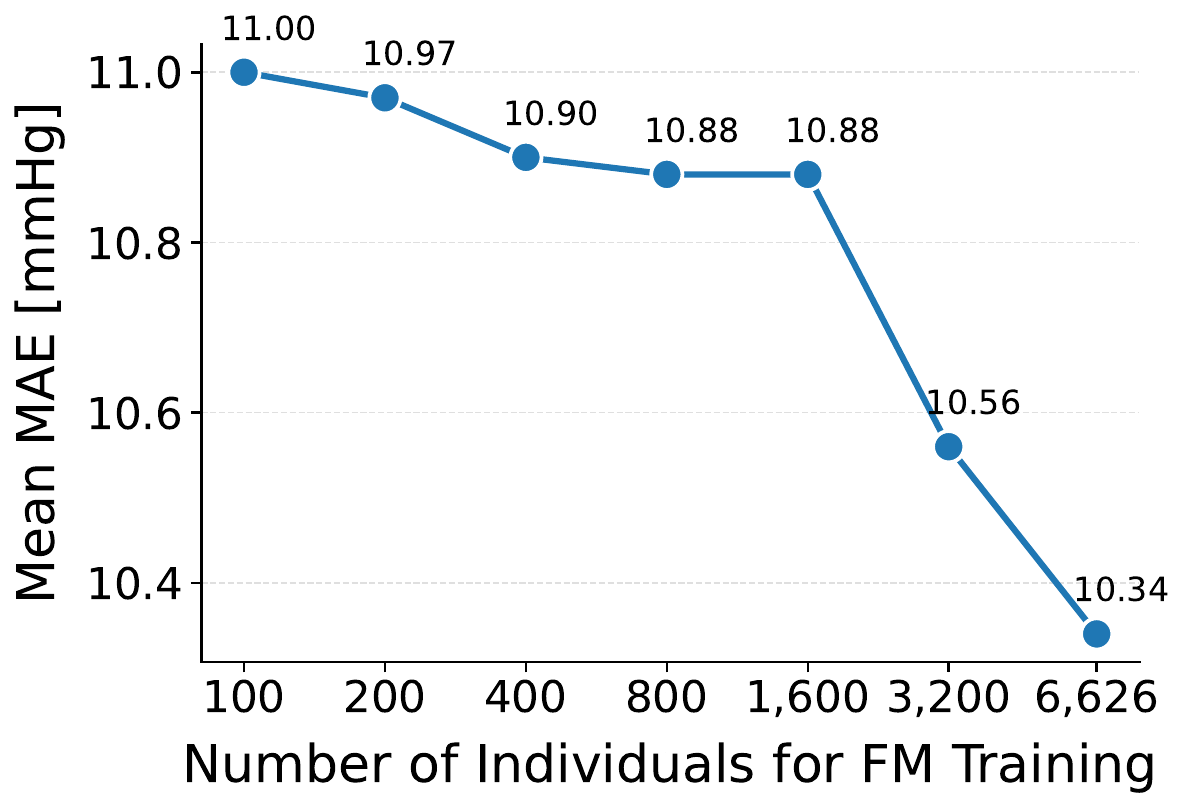}
\includegraphics[scale=0.205]{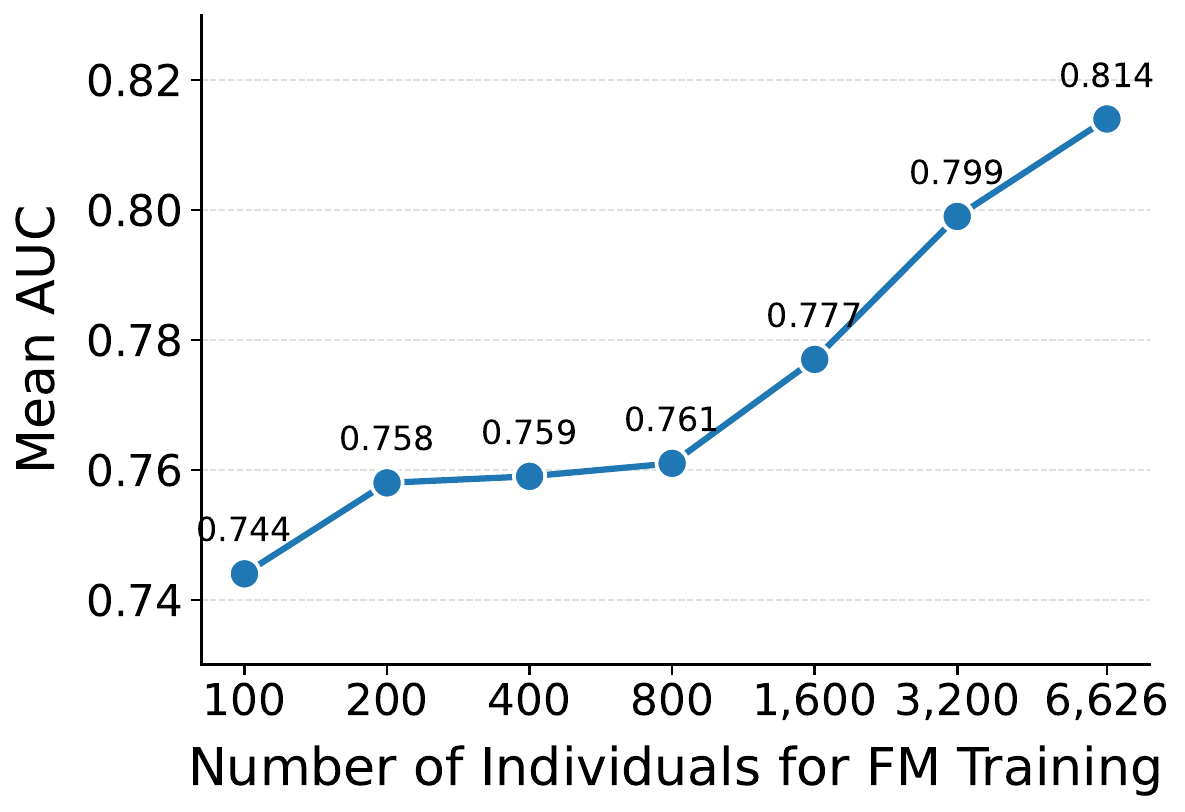}
\end{center}
\vspace{-12pt}
\caption{Downstream regression (left) and classification (right) performance on Iwaki24 as the number of individuals used for FM training increases.}
\label{fig:Scale}
\vspace{-10pt}
\end{figure}

\subsection{Reliability, Robustness, and Scaling}

{\bf Physiological Consistency:}
Face2Blood uses physiological consistency as a confidence score for downstream predictions.
Figure~\ref{fig:Conf} shows that higher confidence is associated with better performance in both regression and classification.
For regression, physiological consistency shows a stronger relationship with prediction performance than U-FaceBP's uncertainty-based confidence score.
Among the top 20\% most confident predictions, the mean MAE across SBP and DBP is approximately 9 mmHg and the mean AUC exceeds 0.90.
These results demonstrate the effectiveness of physiological consistency as a task-independent confidence score.
\\
\vspace{-10pt}
\\
{\bf Cross-camera Robustness:} 
Figure~\ref{fig:Camera} shows downstream performance across cameras.
We compare an FM trained on a single camera for each dataset (Basler for VitalVideos-Worldwide and a webcam for FaceBP) with an FM trained on all five cameras.
The multi-camera FM consistently outperforms the single-camera FM and achieves comparable performance across cameras, demonstrating the effectiveness of multi-camera training and robustness to camera differences.
\\
\vspace{-10pt}
\\
{\bf Performance across Skin Tones:} 
Figure~\ref{fig:Skin} shows downstream regression performance across Fitzpatrick skin types.
We compare three FMs trained on light skin tones (FP 1--3), dark skin tones (FP 4--6), and all skin tones.
Darker skin tones tend to yield larger prediction errors, a well-known challenge in rPPG measurement due to their lower signal-to-noise ratio~\cite{nowara2020meta}.
Nevertheless, the all-skin FM consistently outperforms the light- and dark-skin FMs across all Fitzpatrick skin types.
\\
\vspace{-10pt}
\\
{\bf Scaling:}
Face2Blood is trained on a large-scale dataset of 6,626 individuals.
Figure~\ref{fig:Scale} shows downstream performance as the number of individuals used for FM training increases.
Performance consistently improves with training-set size, with particularly large gains beyond 3,200 individuals.
These results demonstrate the scaling potential of rPPG and face image-based physiological representation learning.

\section{Conclusions and Limitations}
We presented Face2Blood, a physiological FM for predicting multiple blood-related health indicators from face videos.
Trained on face videos from 6.6K individuals, Face2Blood demonstrates strong predictive performance, reliable confidence estimation, robustness across datasets, cameras, and skin tones, and scaling potential.
Its limitations include reliance on blood pressure and contact PPG supervision, a limited scope of downstream tasks as an FM, and modest contributions of rPPG beyond facial appearance for some indicators.
Overall, Face2Blood demonstrates the potential of large-scale multimodal physiological FMs for accessible and non-contact health screening from face videos.

\section*{Acknowledgments}
We thank all participants in the IWAKI Study and the staff of the Iwaki Health Promotion Project. This research was supported by JST Grant Number JPMJCE1302, JPMJCA2201, JPMJPF2210, and JST Moonshot R\&D Grant Number JPMJMS2021.

\vspace{-8pt}

\bibliography{aaai2027}


\clearpage
\setcounter{secnumdepth}{1} 

\appendix
\renewcommand{\thefigure}{\Alph{figure}}
\setcounter{figure}{0}
\renewcommand{\thetable}{\Alph{table}}
\setcounter{table}{0}
\renewcommand{\theequation}{\Alph{equation}}

\section{Dataset Details}
This section provides additional details on the datasets used in our experiments.
\\
\vspace{-10pt}
\\
{\bf Thresholds for Risk Classification:} 
Table~\ref{table:thre} presents the thresholds used to define the “At risk” and “Not at risk” groups, together with the corresponding sample sizes for each blood-related indicator.
The risk groups were defined according to established clinical categories for hypertension~\cite{whelton20182017}, CAVI~\cite{saiki2020new}, serum glucose and HbA1c~\cite{bajaj20262}, and triglycerides~\cite{cleeman2001executive}.
For the LDL/HDL ratio, for which no universally accepted diagnostic cutoff has been established, we adopted conservative thresholds based on its known association with cardiovascular risk~\cite{millan2009lipoprotein}.
Because the “Not at risk” group generally contained more subjects than the “At risk” group, subjects were randomly selected from the “Not at risk” group so that the two classes contained the same number of subjects for each indicator.
Intermediate ranges were excluded because physiological differences near clinical thresholds may be subtle and difficult to capture reliably from face videos.
By focusing on clearly separated low- and high-risk groups, we reduce label ambiguity and assess whether face videos contain detectable information associated with distinct physiological risk states.
This evaluation setting is also consistent with the intended use of Face2Blood for risk screening rather than clinical diagnosis.
\setlength{\tabcolsep}{4pt}
\begin{table}[h]
\caption{Thresholds defining the “At risk” and “Not at risk” groups and their corresponding sample sizes (“At risk” / “Not at risk”) for each blood-related indicator.}
\vspace{-10pt}
\label{table:thre}
\begin{center}
\scalebox{0.72}{
\begin{tabular}{lcccc}  \noalign{\hrule height 1.3pt} \noalign{\smallskip}
        Indicator & At risk & Not at risk & \#Samples   \\ \noalign{\smallskip} \hline
        \noalign{\smallskip} 
        HT &  SBP $\geq 140$ or DBP $\geq 90$ & SBP $< 120$ and DBP $< 80$ & 295 / 295\\ 
        CAVI & CAVI $\geq 9.0$ & CAVI $< 8.0$ & 144 / 144    \\
        SG & SG $\geq 126$ & SG $< 100$ & 66 / 66    \\
        HbA1c & HbA1c $\geq 6.5$ & HbA1c $< 5.7$ & 73 / 73 \\
        TG & TG $\geq 200$ & TG $< 150$ & 76 / 76 \\
        LH & LH $\geq 3.0$ & LH $< 1.5$ & 70 / 70
        \\ \noalign{\smallskip} \noalign{\hrule height 1.3pt} \noalign{\smallskip}        \multicolumn{4}{c}{HT = Hypertension, CAVI = Cardio-Ankle Vascular Index, SG = Serum Glucose,} \\
        \multicolumn{4}{c}{HbA1c = Hemoglobin A1c, TG = Triglycerides, LH = LDL/HDL Ratio}
        \end{tabular}
}
\end{center}
\end{table}
\setlength{\tabcolsep}{1.4pt}
\setlength{\tabcolsep}{4pt}
\\
\vspace{-10pt}
\\
{\bf Datasets for Foundation Model:} 
Table~\ref{table:fm_camera} summarizes the number of subjects and videos recorded with each camera in the datasets used for foundation-model training.
The reported video counts reflect the training set after two-fold oversampling of samples with SBP below 110 or above 150 mmHg, or DBP below 70 or above 100 mmHg.
VitalVideos-Worldwide~\cite{toye2025vitalvideos} contains approximately 5,000 subjects.
Because some subjects were recorded in multiple sessions, the number of videos exceeds the number of subjects.
FaceBP~\cite{akamatsu2026u} contains approximately 1,000 subjects.
Each subject in FaceBP was recorded in two to five sessions; therefore, the total number of videos is approximately three times the number of subjects.
Overall, the foundation-model training data comprise five cameras, 6,626 unique subjects, and 24,684 videos.
Because some subjects were recorded using multiple cameras, the camera-wise subject counts do not sum to the number of unique subjects.

\begin{figure}[h]
\begin{center}
\includegraphics[scale=0.26]{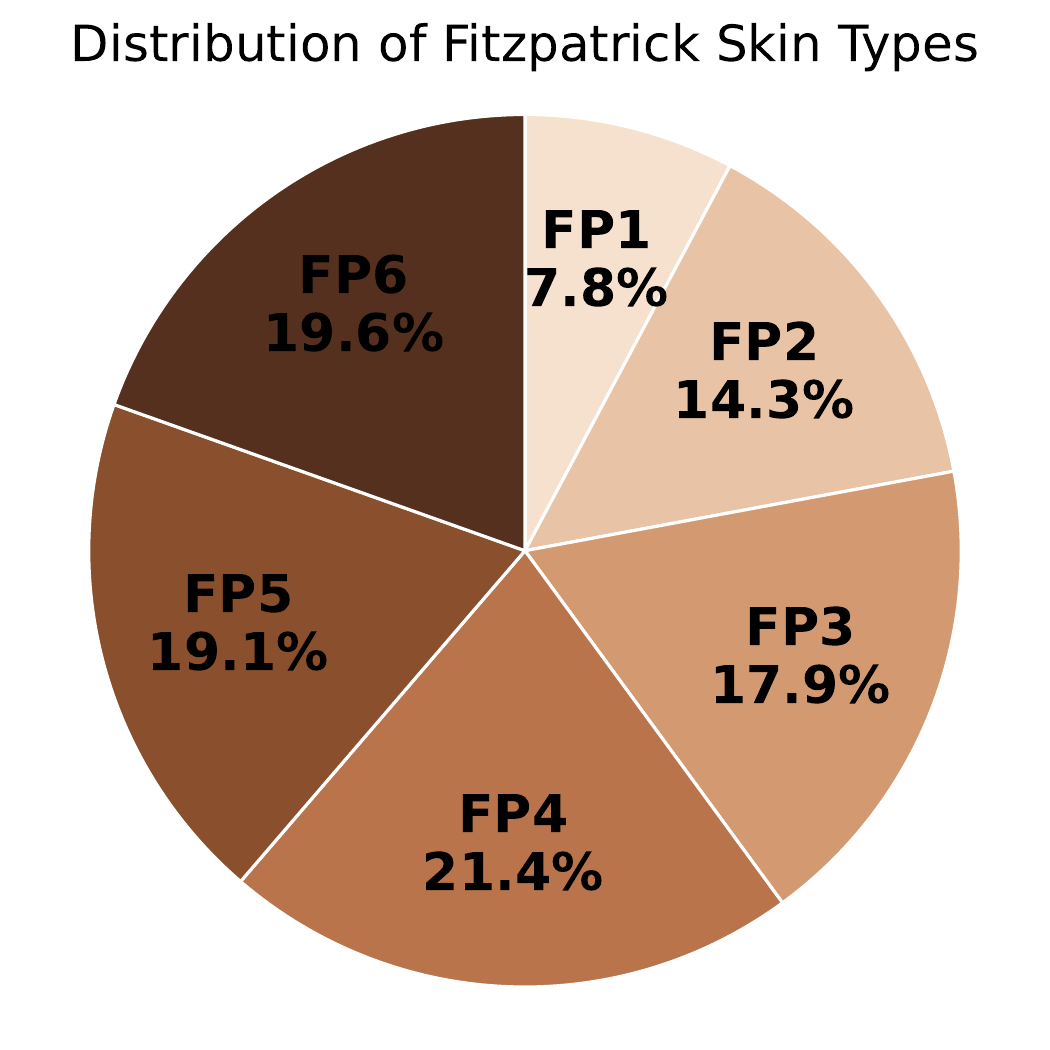}
\end{center}
\vspace{-10pt}
\caption{Distribution of Fitzpatrick (FP) skin types in the foundation-model training data.}
\label{fig:Skin-dist}
\end{figure}

Figure~\ref{fig:Skin-dist} shows the distribution of Fitzpatrick (FP) skin types among the 6,626 unique subjects used for foundation-model training.
All six skin types are represented, with FP 1–3 accounting for approximately 40\% of the samples and FP 4–6 accounting for approximately 60\%. 
This distribution indicates that the pretraining data cover a broad range of skin tones, including substantial representation of darker skin types.
\begin{table}[h]
\caption{Number of subjects and videos recorded with each camera in the datasets used for foundation-model training.}
\vspace{-10pt}
\label{table:fm_camera}
\begin{center}
\setlength{\tabcolsep}{10pt}
\scalebox{0.72}{
\begin{tabular}{llcc} \noalign{\hrule height 1.3pt} \noalign{\smallskip}
Dataset & Camera & \#Subjects & \#Videos
\\ \noalign{\smallskip} \hline
\noalign{\smallskip}
VitalVideos-Worldwide & Basler acA1440-220 & 5,569 & 7,846  \\
 & iPhone 15 Pro & 5,437  & 7,607  \\
\noalign{\smallskip} \hline
\noalign{\smallskip}
FaceBP & Logitech C920n & 1,057  & 3,536  \\
& Google Pixel 7 & 1,036  & 3,427  \\
& iPhone 14 & 856  & 2,268  \\
\noalign{\smallskip} \hline
\noalign{\smallskip}
\textbf{Total} & \textbf{5 cameras} & \textbf{6,626} & \textbf{24,684}
\\ \noalign{\smallskip} \noalign{\hrule height 1.3pt}
\end{tabular}
}
\end{center}
\end{table}
\\
\vspace{-10pt}
\\
{\bf Datasets for Downstream Tasks:} 
Table~\ref{table:downstream_camera} summarizes the number of subjects and videos recorded with each camera in the datasets used for downstream evaluation.
VitalVideos-Fair, which was held out from VitalVideos-Worldwide, contains approximately 600 subjects.
Because some subjects were recorded more than once, the number of videos is slightly larger than the number of subjects.
Iwaki24 contains approximately 1,100 subjects.
Each subject was recorded once with each available camera; therefore, the number of videos for each camera is equal to the number of subjects.
MSPM~\cite{speth2024mspm} contains 103 subjects, each of whom was typically recorded twice.
Overall, the downstream evaluation datasets comprise six cameras, 1,808 unique subjects, and 4,741 videos.

In the downstream experiments reported in the main manuscript (except for Fig.~\ref{fig:Camera}), we used videos recorded with the Basler acA1440-220 camera for VitalVideos-Fair, the Logitech C920n webcam for Iwaki24, and the DFK 33UX290 camera for MSPM.
The remaining cameras were used for the camera-related analysis in Fig.~\ref{fig:Camera}.
\begin{table}[h]
\caption{Number of subjects and videos recorded with each camera in the datasets used for downstream evaluation.}
\vspace{-10pt}
\label{table:downstream_camera}
\begin{center}
\setlength{\tabcolsep}{10pt}
\scalebox{0.72}{
\begin{tabular}{llcc} \noalign{\hrule height 1.3pt} \noalign{\smallskip}
Dataset & Camera & \#Subjects & \#Videos
\\ \noalign{\smallskip} \hline
\noalign{\smallskip}
VitalVideos-Fair & Basler acA1440-220 & 600  & 626  \\
& iPhone 15 Pro & 580 & 597  \\
\noalign{\smallskip} \hline
\noalign{\smallskip}
Iwaki24 & Logitech C920n & 1,105 & 1,105  \\
& Google Pixel 7 & 1,103 & 1,103  \\
& iPhone 14 & 1,105 & 1,105 \\
\noalign{\smallskip} \hline
\noalign{\smallskip}
MSPM & DFK 33UX290 & 103 & 205  \\
\noalign{\smallskip} \hline
\noalign{\smallskip}
\textbf{Total} & \textbf{6 cameras} & \textbf{1,808} &\textbf{4,741}
\\ \noalign{\smallskip} \noalign{\hrule height 1.3pt}
\end{tabular}
}
\end{center}
\end{table}
\\
\vspace{-10pt}
\\
{\bf Dataset Availability:} 
VitalVideos-Worldwide~\cite{toye2025vitalvideos} and its held-out subset, VitalVideos-Fair, constitute the central data source in this study and cover the majority of the participants used for foundation-model training and downstream evaluation. 
Both datasets are officially and publicly available. 
MSPM~\cite{speth2024mspm}, which is used for downstream blood pressure evaluation, is also publicly available from its official source.
Iwaki24 was newly collected for this study and includes face videos paired with blood pressure, arterial stiffness, and blood test measurements. 
Because the dataset contains sensitive facial and medical information collected under institutional ethics approval and informed consent, it cannot be publicly released under the current consent and data-governance framework. 
Nevertheless, the primary large-scale training data and two of the three downstream evaluation datasets are publicly available. 
This release setting balances reproducibility with the ethical and privacy requirements associated with facial and medical data.

\section{Additional Results}
\begin{figure}[t]
\begin{center}
\includegraphics[scale=0.23]{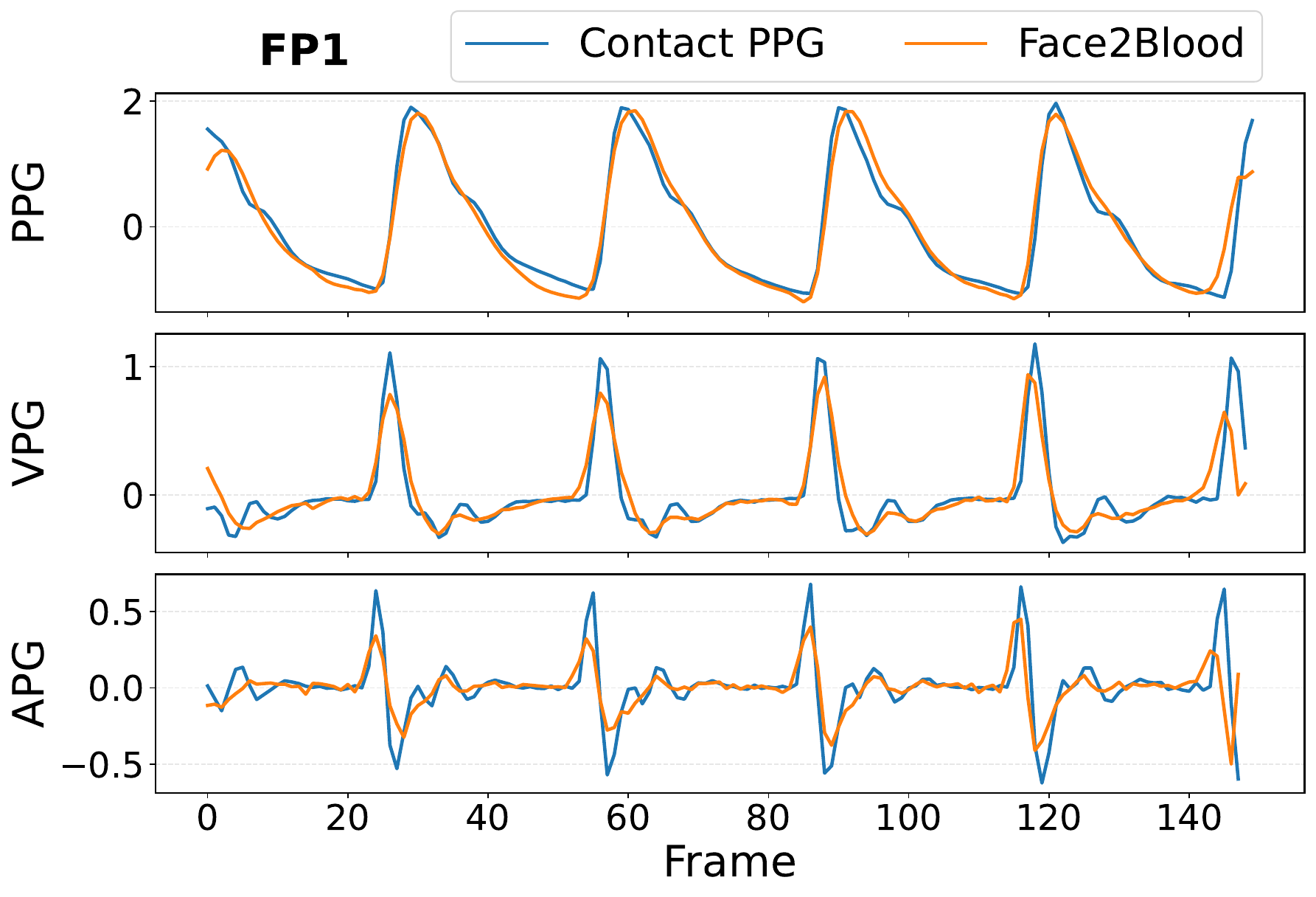}
\includegraphics[scale=0.23]{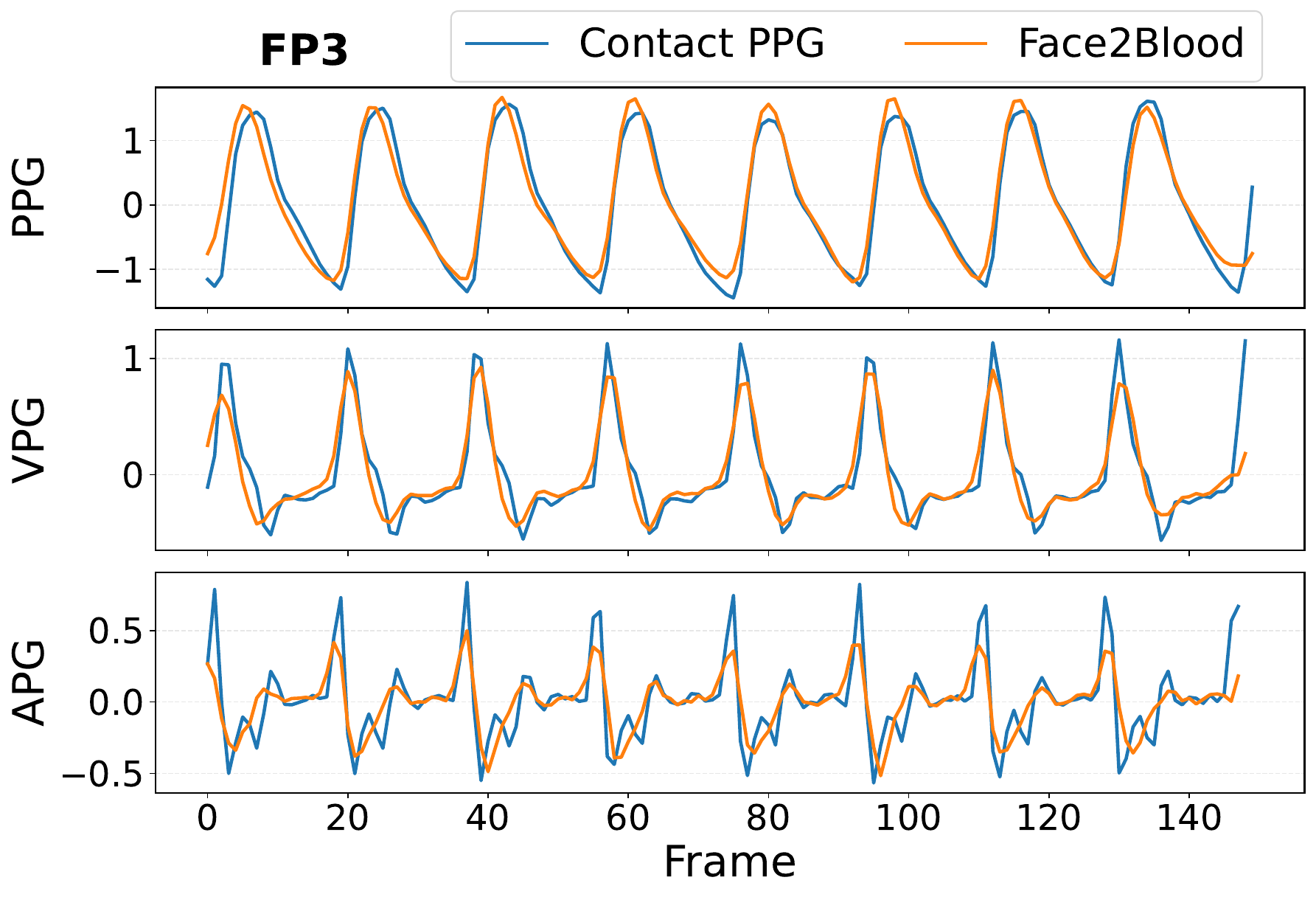}
\includegraphics[scale=0.23]{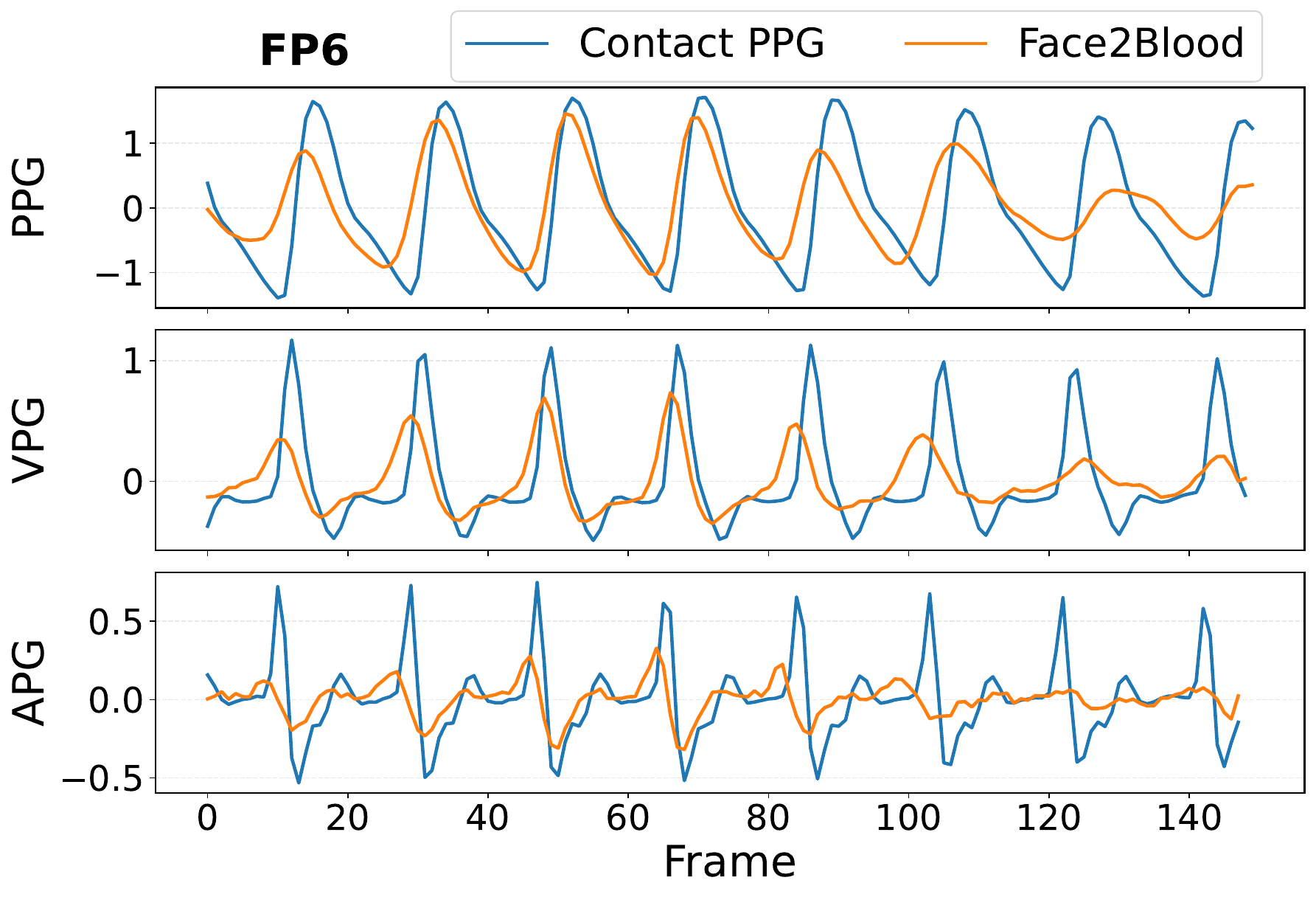}
\end{center}
\vspace{-10pt}
\caption{Representative examples of PPG, VPG, and APG waveforms reconstructed by Face2Blood for subjects with Fitzpatrick skin types FP1, FP3, and FP6. Contact PPG-derived waveforms are shown as references.}
\label{fig:pulse}
\end{figure}

This section presents additional experimental results omitted from the main manuscript due to space constraints.
\\
\vspace{-10pt}
\\
{\bf Comparison with Demographic Baselines:} 
Table~\ref{table:demo} compares Face2Blood with demographic baselines based on gender and age. 
For these baselines, logistic regression classifiers were trained using gender, age, or their combination as input features for each blood-related risk classification task.
Gender alone provides limited predictive performance, whereas age substantially improves performance, particularly for hypertension and CAVI. 
Combining gender and age further improves the mean AUC to 0.746.
Face2Blood achieves a higher mean AUC of 0.814 and outperforms the demographic baselines for five of the six indicators. 
The largest improvements are observed for HbA1c, triglycerides, and the LDL/HDL ratio, suggesting that Face2Blood captures physiological and appearance-related information that is not sufficiently represented by age and gender alone. 
For CAVI, age achieves the highest performance, which is consistent with the strong dependence of arterial stiffness on age.
Overall, these results indicate that Face2Blood provides predictive information beyond basic demographic characteristics, particularly for glucose- and lipid-related risks.
\setlength{\tabcolsep}{4pt}
\begin{table}[h]
\caption{ROC-AUC for blood-related risk classification using demographic baselines and Face2Blood.}
\vspace{-10pt}
\label{table:demo}
\begin{center}
\scalebox{0.69}{
\begin{tabular}{lccccccc}  \noalign{\hrule height 1.3pt} \noalign{\smallskip}
        & \multicolumn{7}{c}{Iwaki24}
        \\ \noalign{\smallskip}
        \cline{2-8}  \noalign{\smallskip}
        & HT & CAVI & SG & HbA1c & TG & LH & Mean  \\ \noalign{\smallskip} \hline
        \noalign{\smallskip} 
        \textit{Demographic}: & & &   \\
        Gender & 0.552 & 0.545 & 0.519 & 0.549 & 0.655 & 0.574 & 0.566 \\
        Age & 0.805 & {\bf 0.895} & 0.795 & 0.734 & 0.536 & 0.458 & 0.704 \\
        Gender+Age & \underline{0.810} & \underline{0.894} & \underline{0.800} & \underline{0.735} & \underline{0.657} & \underline{0.578} & \underline{0.746} \\
        \noalign{\smallskip} \hline \noalign{\smallskip}
        \textit{Physiological \& Facial FM}: & & &   \\
        {\bf Face2Blood} & {\bf 0.852} & 0.882 & {\bf 0.826} & {\bf 0.807} & {\bf 0.755} & {\bf 0.762} & {\bf 0.814}
        \\ \noalign{\smallskip} \noalign{\hrule height 1.3pt} \noalign{\smallskip}
        \end{tabular}
}
\end{center}
\end{table}
\setlength{\tabcolsep}{1.4pt}
\\
\vspace{-10pt}
\\
{\bf Contribution of Input Modalities:} 
Table~\ref{table:modality} evaluates the contribution of the rPPG signal and face image modalities to blood-related risk classification. 
Using the pretrained Face2Blood model, we perform downstream evaluation using either modality alone or both modalities together.
The rPPG-only model performs particularly well for hypertension, reflecting the close relationship between pulse-wave dynamics and blood pressure. 
In contrast, the face-image-only model performs better for the other indicators, suggesting that facial representations provide complementary information relevant to vascular, glucose-related, and lipid-related risks.
Combining the rPPG signal and face image achieves the highest mean AUC of 0.814 and improves performance over the face-image-only model in five of the six tasks. 
These results indicate that the two modalities capture different aspects of physiological and appearance-related information, and that their integration is effective for predicting diverse blood-related health risks.
\setlength{\tabcolsep}{4pt}
\begin{table}[h]
\caption{ROC-AUC for blood-related risk classification using the rPPG signal, face image, and their combination.}
\vspace{-10pt}
\label{table:modality}
\begin{center}
\scalebox{0.69}{
\begin{tabular}{lccccccc}  \noalign{\hrule height 1.3pt} \noalign{\smallskip}
        & \multicolumn{7}{c}{Iwaki24}
        \\ \noalign{\smallskip}
        \cline{2-8}  \noalign{\smallskip}
       Modality & HT & CAVI & SG & HbA1c & TG & LH & Mean  \\ 
        \noalign{\smallskip} \hline \noalign{\smallskip}
        rPPG signal & \underline{0.848} & 0.824 & 0.658 & 0.668 & 0.544 & 0.669 & 0.702 \\
        Face image & 0.806 & \underline{0.858} & \underline{0.782} & {\bf 0.820} & \underline{0.743} & \underline{0.729} & \underline{0.790} \\
        {\bf rPPG signal+Face image} & {\bf 0.852} & {\bf 0.882} & {\bf 0.826} & \underline{0.807} & {\bf 0.755} & {\bf 0.762} & {\bf 0.814}
        \\ \noalign{\smallskip} \noalign{\hrule height 1.3pt} \noalign{\smallskip}
        \end{tabular}
}
\vspace{-10pt}
\end{center}
\end{table}
\setlength{\tabcolsep}{1.4pt}
\\
\vspace{-10pt}
\\
{\bf Effect of Update Strategies:}
Table~\ref{table:update} compares three update strategies for downstream blood-related risk classification.
Updating only the task head already achieves a competitive mean AUC of 0.795 with just 2.05K trainable parameters, indicating that the pretrained representations are readily transferable to the downstream tasks.
Additionally, updating the projection heads further improves performance for HT, CAVI, SG, and LH, resulting in the highest mean AUC of 0.814.
This suggests that modest adaptation of the projection space helps better align the pretrained representations with the characteristics of each downstream task while largely preserving the foundation model.
Full fine-tuning yields a lower mean AUC of 0.772 despite updating all 88.6M parameters, with particularly large performance degradation for SG and TG.
\setlength{\tabcolsep}{4pt}
\begin{table}[h]
\caption{Comparison of update strategies for blood-related risk classification on Iwaki24. ROC-AUC and the number of trainable parameters are reported for each strategy.}
\vspace{-10pt}
\label{table:update}
\begin{center}
\scalebox{0.65}{
\begin{tabular}{lcccccccc}  \noalign{\hrule height 1.3pt} \noalign{\smallskip}
        & & \multicolumn{7}{c}{Iwaki24}
        \\ \noalign{\smallskip}
        \cline{3-9}  \noalign{\smallskip}
       Update & \#Param. & HT & CAVI & SG & HbA1c & TG & LH & Mean  \\ \noalign{\smallskip} \hline
        \noalign{\smallskip} 
        Task head & 2.05K &  \underline{0.823} & 0.834 & \underline{0.795} & {\bf 0.822} & {\bf 0.767} & \underline{0.731} & \underline{0.795} \\
        {\bf Projection+Task heads} & 0.66M &  {\bf 0.852} & {\bf 0.882} & {\bf 0.826} & 0.807 & \underline{0.755} & {\bf 0.762} & {\bf 0.814} \\
        Full fine-tuning & 88.6M & \underline{0.823} & \underline{0.859} & 0.749 & \underline{0.816} & 0.676 & 0.709 & 0.772
        \\ \noalign{\smallskip} \noalign{\hrule height 1.3pt} \noalign{\smallskip}
        \end{tabular}
}
\end{center}
\end{table}
\setlength{\tabcolsep}{1.4pt}
\hspace{-6pt}This result suggests that updating the entire foundation model may lead to overfitting or degradation of the pretrained representations, given the relatively limited size of the downstream dataset.
Overall, updating the projection and task heads provides the best balance between downstream performance and parameter efficiency.
\\
\vspace{-10pt}
\\
{\bf Qualitative Waveform Reconstruction across Skin Types:} 
To qualitatively examine the waveform reconstruction performance, Face2Blood trained on the foundation-model dataset was directly applied to VitalVideos-Fair (videos recorded with the Basler acA1440-220 camera), which was not used during foundation-model training.
Figure~\ref{fig:pulse} presents representative examples of the PPG, first-derivative PPG (VPG), and second-derivative PPG (APG) waveforms reconstructed by Face2Blood for subjects with Fitzpatrick skin types FP1, FP3, and FP6. 
For FP1 and FP3, the reconstructed waveforms generally follow not only the overall temporal patterns but also the finer morphological details of the contact PPG-derived reference signals. 
In contrast, the FP6 example shows larger discrepancies in waveform shape and amplitude, particularly in the derivative waveforms. 
This observation is consistent with previously reported skin-tone-related performance disparities in rPPG, including lower signal-to-noise ratios and larger estimation errors for darker skin tones~\cite{nowara2020meta}.
Nevertheless, the major periodic characteristics remain visible in the reconstructed FP6 waveform.
\\
\vspace{-10pt}
\\
{\bf Variability of Blood Pressure Estimation Errors:} 
The main manuscript reports mean absolute error (MAE) for blood pressure regression. 
Here, we additionally report the standard deviation (STD) of the video-wise absolute errors to characterize the variability of prediction errors across videos.
Table~\ref{table:intra_sd} presents the mean and STD of the absolute errors for the intra-dataset evaluation. 
Face2Blood achieves the lowest mean error in all six evaluation settings and obtains the lowest or second-lowest STD in five of them. 
These results indicate that Face2Blood reduces the average prediction error while generally maintaining low variability in video-wise absolute errors.
\begin{table*}[t]
\caption{Intra-dataset results for SBP and DBP regression. MAE is reported as the mean $\pm$ standard deviation (STD) of video-wise absolute errors. Lower MAE ($\downarrow$) indicates better performance. The best and second-best results are shown in \textbf{bold} and \underline{underline}, respectively.}
\vspace{-10pt}
\label{table:intra_sd}
\begin{center}
\scalebox{0.76}{
\begin{tabular}{lccccccccccc} \noalign{\hrule height 1.3pt} \noalign{\smallskip}
        & \multicolumn{3}{c}{VitalVideos-Fair~\cite{toye2025vitalvideos}} & & \multicolumn{3}{c}{Iwaki24} & & \multicolumn{3}{c}{MSPM~\cite{speth2024mspm}}
        \\ \noalign{\smallskip}
        \cline{2-4} \cline{6-8} \cline{10-12} \noalign{\smallskip}
        & \multicolumn{1}{c}{SBP} & & \multicolumn{1}{c}{DBP} & & \multicolumn{1}{c}{SBP} & & \multicolumn{1}{c}{DBP} & & \multicolumn{1}{c}{SBP} & & \multicolumn{1}{c}{DBP}
        \\ \noalign{\smallskip}
        \cline{2-2} \cline{4-4} \cline{6-6} \cline{8-8} \cline{10-10} \cline{12-12} \noalign{\smallskip}
        Blood pressure estimation methods & MAE $\pm$ STD$\downarrow$ & & MAE $\pm$ STD$\downarrow$ & & MAE $\pm$ STD$\downarrow$ & & MAE $\pm$ STD$\downarrow$ & & MAE $\pm$ STD$\downarrow$ & & MAE $\pm$ STD$\downarrow$
        \\ \noalign{\smallskip} \hline
        \noalign{\smallskip}
        Mean Regressor & 15.18 $\pm$ 12.36 & & 8.93 $\pm$ 7.35 & & 15.92 $\pm$ 11.71 & & 9.55 $\pm$ 7.35 & & 9.08 $\pm$ 6.92 & & 7.15 $\pm$ 5.49 \\
        Zhou et al.~\cite{zhou2019noninvasive} & 15.04 $\pm$ 12.22 & & 8.80 $\pm$ 7.32 & & 15.84 $\pm$ 11.58 & & 9.50 $\pm$ 7.29 & & 8.76 $\pm$ 6.84 & & 6.94 $\pm$ 5.56 \\
        ResNet1D~\cite{schrumpf2021assessment} & 14.79 $\pm$ 12.17 & & 8.82 $\pm$ 7.29 & & 13.91 $\pm$ 10.48 & & 9.08 $\pm$ 7.21 & & 9.90 $\pm$ 6.97 & & 7.07 $\pm$ 5.27 \\
        AlexNet1D~\cite{schrumpf2021assessment} & 15.34 $\pm$ 12.38 & & 8.87 $\pm$ 7.28 & & 15.18 $\pm$ 11.37 & & 9.42 $\pm$ 7.28 & & 10.04 $\pm$ 6.92 & & 7.01 $\pm$ 5.42 \\
        S-Net~\cite{wu2022facial} & 14.19 $\pm$ \underline{11.92} & & 8.73 $\pm$ 7.08 & & 13.75 $\pm$ 10.53 & & 9.12 $\pm$ 7.14 & & 9.08 $\pm$ 6.89 & & 6.75 $\pm$ 5.28 \\
        FS-Net~\cite{wu2022facial} & 14.40 $\pm$ {\bf 11.82} & & \underline{8.62} $\pm$ 7.03 & & 13.73 $\pm$ 10.46 & & 9.07 $\pm$ 7.05 & & 9.59 $\pm$ 6.79 & & \underline{6.74} $\pm$ 5.58 \\
        CWT-CNN~\cite{trirongjitmoah2024assessing} & 15.46 $\pm$ 12.30 & & 8.80 $\pm$ 7.28 & & 15.20 $\pm$ 11.36 & & 9.31 $\pm$ 7.28 & & 9.48 $\pm$ 7.05 & & 6.82 $\pm$ 5.36 \\
        U-FaceBP~\cite{akamatsu2026u} & \underline{13.79} $\pm$ 11.98 & & 8.65 $\pm$ \underline{6.98} & & \underline{12.65} $\pm$ {\bf 9.88} & & \underline{8.68} $\pm$ \underline{6.95} & & \underline{8.09} $\pm$ \underline{6.20} & & 6.79 $\pm$ \underline{5.09} \\
        {\bf Face2Blood (Ours)} & {\bf 13.58} $\pm$ 11.96 & & {\bf 8.34} $\pm$ {\bf 6.88} & & {\bf 12.12} $\pm$ \underline{9.91} & & {\bf 8.56} $\pm$ {\bf 6.85} & & {\bf 7.97} $\pm$ {\bf 5.33} & & {\bf 6.29} $\pm$ {\bf 4.93}
        \\ \noalign{\smallskip} \noalign{\hrule height 1.3pt}
\end{tabular}
}
\end{center}
\end{table*}
\setlength{\tabcolsep}{1.4pt}
\\
\vspace{-10pt}
\\
{\bf Effect of BPCL's Soft Similarity Structure:}
To assess BPCL's soft similarity structure, we replace BPCL with direct blood pressure regression from concatenated latent variables $[Z_{\rm rPPG}, Z_{\rm Face}]$ while retaining PML. 
This blood pressure variant achieves a mean AUC of 0.781 versus 0.814 for BPCL+PML. 
Results are comparable for vascular and glucose-related risks, whereas BPCL+PML performs substantially better on lipid-related risks. 
Direct blood pressure regression may over-specialize representations for blood pressure prediction, while soft similarity learning may preserve features useful for broader transfer.
\\
\vspace{-10pt}
\\
{\bf Hypertension Classification on VitalVideos-Fair:}
We evaluate balanced hypertension classification on VitalVideos-Fair.
Face2Blood achieves a ROC-AUC of 0.769, outperforming strong baselines, PaPaGei+FaRL (0.705) and Pulse-PPG+FaRL (0.679), demonstrating the effectiveness of Face2Blood on a public dataset.
\\
\vspace{-10pt}
\\
{\bf Heart Rate Estimation Performance:}
We evaluate heart rate estimation performance between rPPG and contact PPG signals on VitalVideos-Fair using 10-s windows with a 1-s step. 
Face2Blood achieves an MAE of 1.57 bpm, substantially lower than the 4.51 bpm achieved by CHROM~\cite{de2013robust}.
Across FP skin types (FP1–FP6), the MAEs are 0.90, 0.54, 0.63, 1.35, 1.73, and 4.28 bpm, respectively. 
Consistent with prior studies, errors generally increase for darker skin tones, although even the FP6 error remains below CHROM's overall MAE of 4.51 bpm.
\\
\vspace{-10pt}
\\
{\bf Supplementary Information on Ablation Study:}
We supplement the ablation study for representation learning (Table~\ref{table:ablation}).
First, CLIP and BPCL serve the same role of aligning cross-modal representations. 
Since samples paired by CLIP necessarily share the same blood pressure labels, CLIP-style positive pairs are already incorporated into BPCL. 
We therefore do not include a CLIP+BPCL configuration.
Second, Table~\ref{table:ablation} shows that BPCL alone improves prediction performance for vascular and glucose-related risks over CLIP but reduces lipid-related performance. 
CLIP+PML may involve competing objectives between cross-modal alignment limited to instance-level matching and pulse morphology learning, explaining its performance drop. 
In contrast, BPCL's physiology-aware alignment may be more compatible with PML, improving lipid-related prediction.
Third, we evaluate blood pressure regression on VitalVideos-Fair (SBP/DBP MAE in mmHg): CLIP (14.30/8.72), CLIP+PML (14.93/9.07), BPCL (13.55/8.23), PML (14.29/8.78), and BPCL+PML (13.58/8.34). 
Although BPCL alone performs slightly better for blood pressure regression, BPCL+PML achieves the highest overall performance across blood-related risk classification tasks (Table~\ref{table:ablation}).
\\
\vspace{-10pt}
\\
{\bf Comparison of Physiological Consistency with Standard Confidence Baselines:}
For the top 20\% of samples (Fig.~\ref{fig:Conf}, right), physiological consistency achieves a mean AUC of 0.911 ± 0.042, outperforming softmax confidence (0.899 ± 0.104) and random selection (0.817 ± 0.081). 
Moreover, softmax confidence tends to favor "not at risk" samples, whereas physiological consistency shows little such bias.
\\
\vspace{-10pt}
\\
{\bf Statistical Significance Tests:}
We conduct video-level significance tests for blood pressure regression MAE (Table~\ref{table:intra}) on VitalVideos-Fair and Iwaki24, which have relatively large sample sizes. 
The Wilcoxon signed-rank test shows that Face2Blood significantly outperforms the other methods (p < 0.05), except for SBP against U-FaceBP on VitalVideos-Fair and DBP against U-FaceBP on Iwaki24.
To assess statistical significance in risk classification (Table~\ref{table:risk}), we compute 95\% confidence intervals for AUC differences using paired bootstrap resampling (10,000 iterations). 
Although significance is not achieved for some indicators (e.g., CAVI: 0.882 vs. 0.880), the confidence intervals for mean AUC differences exclude zero, confirming that Face2Blood significantly outperforms the other methods.
Using the same paired bootstrap approach, we further confirm that Face2Blood achieves significantly higher mean AUCs than all demographic baselines (Table~\ref{table:demo}) and all unimodal models (Table~\ref{table:modality}).
\\
\vspace{-10pt}
\\
{\bf Subgroup Analysis:}
To evaluate blood pressure regression performance within age subgroups, we divide the Iwaki24 dataset into younger ($<$40 years) and older ($\ge$60 years) groups. 
The SBP/DBP correlation coefficients are 0.491/0.315 for the younger group and 0.396/0.229 for the older group, demonstrating positive correlations within both subgroups. 
Although these correlations are lower than the overall correlations of 0.610/0.415, these results indicate that Face2Blood retains some ability to rank blood pressure within age subgroups, suggesting that its predictions do not rely solely on age-related facial appearance.
\\
\vspace{-10pt}
\\
{\bf Impact of Video Length:}
Both foundation model training and downstream tasks sample 5-second clips, making 5 seconds the minimum required video length. 
For blood-related risk classification, the mean AUCs across different video durations are 0.807 (5s), 0.809 (10s), 0.811 (20s), and 0.814 (30s, original duration). 
These results demonstrate that longer videos slightly improve performance, but the differences are relatively small.
\\
\vspace{-10pt}
\\
{\bf Comparison of Indoor and Outdoor Environments:}
VitalVideos-Fair includes recordings from over 30 locations, covering diverse lighting conditions with artificial and natural illumination in both indoor and outdoor environments~\cite{toye2025vitalvideos}. 
Our indoor and outdoor comparison yields SBP/DBP MAEs of 12.73/7.87 and 15.05/9.16 mmHg, respectively, showing lower errors indoors.

\section{Implementation Details}

{\bf Segment Sampling for Downstream Tasks:}
For downstream tasks, as in foundation-model training, ten 5-second segments are randomly sampled from each video in every epoch.
During inference, ten segments are sampled from each video in the same manner, and their predictions are averaged to produce a single final prediction for that video.
\\
\vspace{-10pt}
\\
{\bf Normalization:}
The RGB signals extracted from the face videos and the contact PPG signals are independently standardized along the temporal dimension using z-score normalization.
For PML, each single-beat waveform is additionally normalized to the range $[0,1]$ before calculating $sVRI$ and $VPG_{max/min}$.
This min--max normalization aligns the amplitude ranges of the single-beat waveform templates, allowing these morphology-related descriptors to be calculated consistently across samples.
In addition, the calculated $SQI$ value is clipped to the range $[0.01,1]$ to prevent extreme values from destabilizing the training process.
For blood pressure estimation in the downstream task, the target blood pressure values are standardized during training to have zero mean and unit variance.
During inference, the predicted values are transformed back to the original blood pressure scale using the mean and standard deviation calculated from the training data.
\\
\vspace{-10pt}
\\
{\bf Implementation of Blood Pressure Baselines:}
The blood pressure regression baselines are implemented following the implementation details described in U-FaceBP~\cite{akamatsu2026u}, including the procedure used to estimate BMI from face images.
Method-specific hyperparameters are set according to the corresponding original papers, whereas basic training settings, including the learning rate, batch size, number of epochs, number of sampled segments, and cross-validation protocol, are kept consistent with those used for Face2Blood.
Several datasets used in our experiments do not provide measured BMI, although some original methods require BMI as an input.
For these methods, we therefore use BMI estimated from face images instead of measured BMI.
This setting enables comparison under a common input condition in which all required information is derived solely from face videos.
\\
\vspace{-10pt}
\\
{\bf Confidence Score for U-FaceBP:}
The uncertainty-based confidence score for U-FaceBP is calculated following the original paper.
Specifically, aleatoric uncertainty and epistemic uncertainty estimated using Monte Carlo dropout are computed, and their sum is used as the total predictive uncertainty.
Samples with lower total uncertainty are regarded as having higher prediction confidence.
\\
\vspace{-10pt}
\\
{\bf Nested Subject Sampling for Scaling Analysis:}
For the scaling experiment in Fig.~\ref{fig:Scale}, subjects are randomly selected once to construct nested training subsets.
Specifically, all subjects included in a smaller subset are also included in every larger subset.
This nested design reduces variation caused by differences in subject composition across training-set sizes, allowing the effect of increasing the amount of training data to be evaluated more consistently.

\section{Discussion}

{\bf Does Face2Blood learn physiologically relevant information?}
Several experimental results support the interpretation that Face2Blood learns predictive information related to physiological state.
First, Table~\ref{table:ablation} of the main manuscript shows that BPCL combined with PML improves the mean AUC from 0.778 for standard CLIP-based representation learning to 0.814.
This result suggests that incorporating blood pressure similarity and pulse morphology into representation learning is beneficial for downstream blood-related risk classification.

At the same time, we acknowledge that face images are a strong source of information for these tasks. 
Facial appearance may reflect characteristics associated with age, adiposity, and metabolic status, all of which can be related to blood-related health risks. 
However, the modality analysis in Table~\ref{table:modality} shows that the rPPG-only model outperforms the face-image-only model for hypertension, with AUCs of 0.848 and 0.806, respectively. 
Moreover, combining rPPG signals and face images improves performance over the face-image-only model for five of the six indicators and increases the mean AUC from 0.790 to 0.814. 
These results indicate that rPPG provides additional predictive information beyond facial appearance alone.

Face2Blood also clearly outperforms a baseline using only gender and age, achieving a mean AUC of 0.814 compared with 0.746, as shown in Table~\ref{table:demo}.
This further suggests that its performance cannot be explained solely by basic demographic information.

We do not claim that Face2Blood directly measures blood biomarkers from rPPG signals and facial appearance, or establishes a causal relationship between facial characteristics and blood-related indicators. 
The model relies substantially on facial information, and the current evidence is not sufficient for clinical diagnosis.
Nevertheless, using appearance-related cues is not inherently inconsistent with the intended goal of low-burden risk screening. 
Taken together, the results support the interpretation that Face2Blood learns predictive information associated with physiological state from both rPPG signals and face images.
\\
\vspace{-10pt}
\\
{\bf Is it appropriate to describe Face2Blood as a foundation model?}
We use the term physiological foundation model in line with recent PPG foundation models, including PaPaGei~\cite{pillaipapagei}, Pulse-PPG~\cite{saha2025pulse}, and SiamQuality~\cite{ding2024siamquality}. 
Face2Blood extends this line of work to face-video-based physiological representation learning using rPPG signals and face images.

Face2Blood is pretrained on a large-scale dataset in the context of rPPG research, comprising 24,684 one-minute face videos from 6,626 individuals recorded using five cameras and covering Fitzpatrick skin types 1--6. 
The learned representations are then transferred to seven downstream tasks, including blood pressure regression and six blood-related risk classification tasks.

Moreover, the parameter-intensive feature extractors are shared across downstream tasks. As shown in Table~\ref{table:update}, updating only the lightweight task head, with 2.05K trainable parameters, already achieves a competitive mean AUC of 0.795. 
This result indicates that the pretrained representations can be directly reused for downstream tasks with minimal task-specific adaptation.

Therefore, Face2Blood is not positioned as a general-purpose vision foundation model. 
Rather, it is positioned as a domain-specific physiological foundation model pretrained on large-scale face-video data and designed to provide transferable representations for multiple blood-related health prediction tasks.

\end{document}